\documentclass[11pt]{article}

\usepackage[preprint]{acl}

\usepackage{times}
\usepackage{latexsym}
\usepackage[T1]{fontenc}
\usepackage[utf8]{inputenc}
\usepackage{microtype}
\usepackage{inconsolata}
\usepackage{graphicx}
\usepackage{booktabs}
\usepackage{colortbl}
\usepackage{multirow}
\usepackage{amsmath}
\usepackage{amssymb}

\DeclareMathOperator{\sg}{sg}

\title{Turning Disagreement Into Supervision:\\Clipped-Token Suppression in On-Policy Self-Distillation}

\author{
  Yuan Lei\textsuperscript{1,2}\hspace{0.85em}Jian Xue\textsuperscript{1}\hspace{0.85em}Shun Mao\textsuperscript{1,2}\hspace{0.85em}Hao Wu\textsuperscript{1,2}\hspace{0.85em}Yi Liu\textsuperscript{2,*}\hspace{0.85em}Ke Lu\textsuperscript{1,3,*}\\[3pt]
  {\normalfont\normalsize\textsuperscript{1}University of Chinese Academy of Sciences, Beijing, China}\\
  {\normalfont\normalsize\textsuperscript{2}State Key Laboratory of Communication Content Cognition, People's Daily Online, Beijing, China}\\
  {\normalfont\normalsize\textsuperscript{3}Peng Cheng Laboratory, Shenzhen, China}\\[2pt]
  {\normalfont\small\textsuperscript{*}\,Corresponding authors.}
}
\hypersetup{
  pdftitle={Turning Disagreement Into Supervision: Clipped-Token Suppression in On-Policy Self-Distillation},
  pdfauthor={Yuan Lei, Jian Xue, Shun Mao, Hao Wu, Yi Liu, Ke Lu},
  pdflang={en}
}

\begin{document}
\maketitle

\begin{abstract}
On-policy self-distillation (OPSD) typically gives the teacher privileged access to a reference solution. How can students improve without one? Pointwise clipping turns teacher--student disagreement into supervision, outperforming forward KL more often under stronger initial disagreement. We decompose clipped updates into clipped-token suppression and preference matching among the remaining tokens. Although the teacher assigns clipped tokens higher probabilities than the student does, suppression lowers their logits. On Shortest Path with neutral text, restoring suppression alone at otherwise masked positions raises Qwen3-4B-Instruct-2507 accuracy by 8.4 percentage points, versus 0.5 for preference matching alone. Suppression alone thus recovers most of clipping's early gains. We prove that student entropy bounds suppression strength at each position. Token-level analysis shows that suppression concentrates at high-entropy positions and that teacher predictions guide update locations and directions. Relocating or reversing simplified top-token updates reduces accuracy. Across three procedural tasks, reference solutions offer no consistent advantage over neutral text under clipping. Suppression yields gains over masking on all three procedural tasks and in competition math, with a similar trend on OLMo-3-7B-Think. With or without reference solutions, pointwise clipping can turn local teacher--student disagreement into useful supervision through clipped-token suppression.
\end{abstract}

\section{Introduction}
\label{sec:intro}

In post-training large language models for reasoning, reinforcement learning typically relies on sparse outcome rewards from external verifiers. On-policy self-distillation (OPSD) \citep{zhao2026opsd} provides dense supervision without requiring a verifier to score the student's answers. A frozen copy of the student serves as the teacher and receives privileged information \citep{vapnik2015privileged}, such as a reference solution to the problem at hand. At each position, the teacher provides a next-token distribution conditioned on the reasoning prefix sampled by the student. A common explanation for why OPSD works is that access to the reference solution helps the teacher solve the problem and correct mistakes. Indeed, given a prefix that already contains a mathematical error, a teacher with access to the reference solution is more likely to correct the error and arrive at the right answer \citep{qiu2026privileged}.

Yet students can improve when the teacher sees an example from another problem \citep{ichihara2026privileged}, a role instruction \citep{ren2026opsrd}, or even the same meaningless text for every problem \citep{he2026moving}. A striking detail in the last case is that standard forward KL leaves accuracy close to its initial level, whereas clipping individual vocabulary terms yields large gains. This is surprising for an operation introduced to stabilize training. Clipping can reverse the gradient on precisely the tokens that the teacher favors, a reversal linked to repetitive generation late in training \citep{huang2026clipping}. \textbf{Where does useful supervision come from when the teacher lacks a reference solution?} In particular, when and where can reversing the update help the student?

\begin{figure*}[t]
\centering
\includegraphics[width=\textwidth]{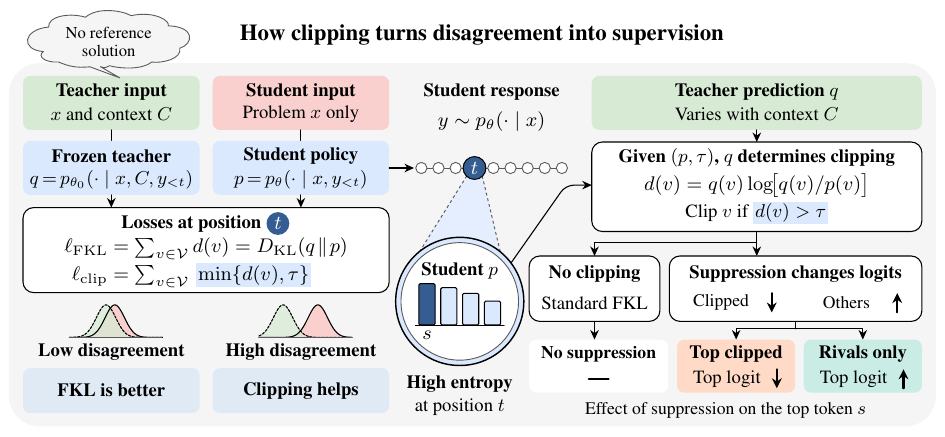}
\caption{\textbf{Pointwise clipping in answer-free OPSD.} On Shortest Path, clipping outperformed forward KL when initial disagreement was strong. At the highlighted high-entropy position, suppression lowers the student's top logit if the top token is clipped and raises it if only competitors are clipped.}
\label{fig:overview}
\end{figure*}

Pointwise clipping can turn teacher--student disagreement into supervision (Figure~\ref{fig:overview}). Clipping more often improves on forward KL when the teacher context induces stronger initial disagreement. To identify the source of the gain, we decompose the update at each position where clipping occurs. \emph{Clipped-token suppression} lowers the clipped logits and raises the others in proportion to the student's probabilities. \emph{Preference matching} adjusts the relative logits of the remaining tokens toward the teacher's preferences. Suppression drives most early gains. Student entropy limits its strength, while the teacher's prediction at each prefix determines which tokens it targets.

We test this account on Qwen3-4B-Instruct-2507 (hereafter Qwen3-4B) and OLMo-3-7B-Think (hereafter OLMo-3-7B). Our tasks cover Shortest Path, Knights \& Knaves, Countdown, and competition mathematics from AIME and HMMT. We make four contributions.

\paragraph{Linking initial disagreement to gains from pointwise clipping.}
Across seven answer-free teacher contexts on Shortest Path, clipping outperforms both forward KL and the initial model only in the four with the strongest initial disagreement. Repeating one instruction 64 times instead of once increases disagreement and raises accuracy under clipping by 8.1 percentage points, from below to above the initial model.

\paragraph{Isolating the effect of clipped-token suppression.}
Our decomposition separates clipped-token suppression from matching the teacher's preferences among the remaining tokens. In four-arm ablations, restoring suppression alone at masked positions recovers most of the early gains from clipping.

\paragraph{Distinguishing the roles of student entropy and teacher predictions.}
We prove that student entropy bounds suppression strength at each position. Suppression concentrates at high-entropy positions, but interventions show that the positions and directions of teacher-guided updates also matter.

\paragraph{Testing generalization and reassessing the role of privileged information.}
We replicate the gains from suppression on Knights \& Knaves, with similar trends on competition math and with OLMo-3-7B. Reference solutions are expected to help teachers solve problems and correct errors. Yet under clipping, they offer no consistent advantage over neutral text across three procedural tasks. Both can induce teacher--student disagreement that clipping turns into effective supervision.

\section{Related Work}
\label{sec:related}

\paragraph{On-policy self-distillation and teacher context.}
Matching teacher predictions on student-generated prefixes reduces exposure bias \citep{agarwal2024gkd}. Drawing on privileged information \citep{vapnik2015privileged} and context distillation \citep{snell2022context}, OPSD gives a frozen copy of the student access to a reference solution \citep{zhao2026opsd}. This can help the teacher correct errors \citep{qiu2026privileged}. Substituting a solution of similar length from another problem reduces accuracy relative to a matched solution \citep{zhang2026privileged}, yet such examples can still yield gains over the initial model when the teacher sees the original question \citep{ichihara2026privileged}. We examine how disagreement induced by answer-free contexts relates to clipping gains, whether clipping outperforms forward KL when a stronger teacher sees only the question, and whether the teacher needs the original question when scoring the student's reasoning prefix.

\paragraph{Pointwise clipping and gradient reversal.}
\citet{hossain2026scaling} and \citet{huang2026clipping} show that clipping reverses the logit gradient on clipped tokens. The latter link this reversal to late-stage repetition. \citet{he2026moving} interpret clipping as renormalizing the teacher distribution over unclipped tokens and weighting the loss by their total teacher probability. Even with meaningless teacher context, clipping yields longer reasoning and higher accuracy than standard forward KL. However, existing gradient analyses and training results leave open how much clipped-token suppression and preference matching each contribute to the gains. We isolate their contributions by restoring each component separately at otherwise masked positions.

\paragraph{Entropy and token-level supervision.}
\citet{jin2026entropy} use teacher entropy to introduce forward KL into reverse-KL distillation \citep{gu2024minillm} to preserve diversity. \citet{ren2026opsrd} combine expert roles with an explicit selection of the highest-entropy half of each student response. Under a uniform clipping rule, suppression naturally concentrates at high-entropy positions. We prove that student entropy bounds suppression strength at each position and show through interventions that teacher predictions guide where and in which direction to update.

\section{Empirical Observations}
\label{sec:disagreement}

\subsection{Experimental Setup}
\label{sec:setup}

We vary the teacher context and training loss independently. In our main experiments, both models start from Qwen3-4B-Instruct-2507 \citep{yang2025qwen3}. We call the initial student Base. Given a question $x$, the student samples a response $y$ from its current policy. Only the frozen teacher sees the extra text $C$, which we call the \emph{teacher context}. Both models score the same prefix at position $t$ using their respective next-token distributions
\[
p_{\theta,t}=p_\theta(\cdot\mid x,y_{<t}),\quad q_{C,t}=p_{\theta_0}(\cdot\mid x,C,y_{<t}).
\]

\paragraph{Pointwise clipping.}
At one position, write $p$ and $q$ for the student and teacher distributions. Each token $v\in\mathcal V$ contributes $d(v)=q(v)\log[q(v)/p(v)]$ to forward KL. We compare standard forward KL (\texttt{FKL}) with pointwise clipping (\texttt{clip}) using the losses
\begin{equation}
\label{eq:clip}
\begin{aligned}
\ell_{\mathrm{FKL}} &= \sum_{v\in\mathcal V} d(v),\\
\ell_{\mathrm{clip}} &= \sum_{v\in\mathcal V}\min\{d(v),\tau\}.
\end{aligned}
\end{equation}
The default clipping threshold is $\tau=0.05$. Let $A=\{v:d(v)>\tau\}$ and $B=\mathcal V\setminus A$. A position \emph{triggers} clipping if $A$ is nonempty. Each step uses the full vocabulary at every valid position in 16 fresh student responses, without reward feedback.

\paragraph{Answer-free contexts.}
All seven contexts retain the question and omit its solution. \emph{Neutral text} replaces reference field values with ordinary prose, matching the original input length to within four tokens. Each other context appends an instruction such as \emph{Knows answer}, which asks the teacher to assume it knows the answer (Appendix~\ref{app:input}).

\paragraph{Tasks.}
Our main analysis uses Shortest Path from Reasoning Gym \citep{stojanovski2025reasoninggym}. A route is correct if it reaches the goal using only legal moves and its length matches the shortest distance computed by breadth-first search. We test generalization on two other procedural tasks and competition math. In Knights \& Knaves (K\&K), the model infers characters' identities from logical statements. In Countdown, it combines the given numbers into an expression that equals a target value. We evaluate math reasoning on AIME 2024, AIME 2025, and the February 2025 HMMT.

\paragraph{Metrics.}
To compute Avg@$k$, we sample $k$ responses independently for each problem and average the per-problem fractions of correct responses. We train Qwen3-4B-Instruct-2507 separately on each procedural task and report Avg@5 on 256 problems per task. Qwen3-4B-Instruct-2507 and OLMo-3-7B-Think use the same K\&K problems. We report Avg@16 for each math exam and weight the three exams equally when computing their average. Appendices~\ref{app:input} and~\ref{app:scope} detail the evaluation sets, decoding, and scoring.

\paragraph{Statistical analysis.}
Unless otherwise noted, we report step-20 means over training seeds 42 and 43 and list individual scores in that order. We compute differences in percentage points (pp) before rounding. For the three procedural tasks, we obtain paired 95\% confidence intervals within each training seed by resampling problems 10,000 times within evaluation groups. We keep all responses to a problem together across methods. On K\&K and Countdown, we also report intervals for the mean over the two fixed training seeds (Appendix~\ref{app:procedural}).

\subsection{Initial Disagreement and Clipping Gains}
\label{sec:initial}

To measure initial disagreement, we fix 16 initial student responses per seed (one per question) across all seven contexts. For each seed, we average forward KL over the $N$ valid positions,
\begin{equation}
\label{eq:k0}
K_0(C)=\frac{1}{N}\sum_{i=1}^{N}
\operatorname{KL}(q_{C,i}\Vert p_{\theta_0,i}).
\end{equation}
We average seeds equally and report $10^3 K_0$ with $K_0$ in nats per token. Both objectives share this estimate for each context.

\begin{table}[t]
\centering
\small
\setlength{\tabcolsep}{1.6pt}
\renewcommand{\arraystretch}{1.01}
\begin{tabular*}{\columnwidth}{@{\extracolsep{\fill}}lrrrrr@{}}
\toprule
& & \multicolumn{2}{c}{Accuracy (\%)} & \multicolumn{2}{c}{Clip gain (pp)}\\
\cmidrule(lr){3-4}\cmidrule(l){5-6}
Context & $10^3 K_0$ & FKL & clip & vs.\ FKL & vs.\ Base\\
\midrule
Can solve & 4.441 & \textbf{72.85} & 72.50 & $-0.35$ & $+1.64$\\
Has read & 4.548 & \textbf{71.25} & 68.75 & $-2.50$ & $-2.11$\\
Doesn't know how & 4.838 & \textbf{72.15} & 67.50 & $-4.65$ & $-3.36$\\
\midrule
Already solved & 5.871 & 69.80 & \textbf{78.28} & $+8.48$ & $+7.42$\\
Knows answer & 7.857 & 65.82 & \textbf{78.98} & $+13.16$ & $+8.13$\\
Neutral text & 8.236 & 68.44 & \textbf{78.36} & $+9.92$ & $+7.50$\\
Doesn't understand & 8.748 & 61.80 & \textbf{75.47} & $+13.67$ & $+4.61$\\
\midrule
\multicolumn{3}{@{}l}{Base (initial student, step~0)} &
\multicolumn{3}{r@{}}{Avg@5 = 70.86\%}\\
\bottomrule
\end{tabular*}
\caption{\textbf{Initial KL and clipping gains on Shortest Path.} Bold marks the higher mean Avg@5 in each row. All contexts share one Base evaluation.}
\label{tab:context}
\end{table}

\paragraph{Disagreement across contexts.}
In the three contexts with the lowest $K_0$, clip trails FKL in mean accuracy. In the other four, it outperforms FKL by 8.48--13.67~pp and Base by 4.61--8.13~pp (Table~\ref{tab:context}). Clipping is more effective when initial disagreement is high.

\begin{figure}[t]
\centering
\includegraphics[width=\columnwidth]{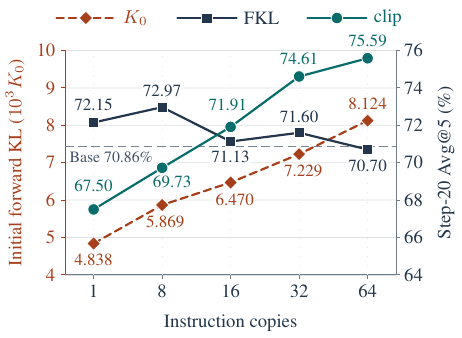}
\caption{\textbf{Repeating the \emph{Doesn't know how} instruction on Shortest Path.} Initial KL and clipping accuracy rise steadily, while FKL accuracy fluctuates slightly.}
\label{fig:repetition}
\end{figure}

\paragraph{Repeating one instruction.}
From one to 64 copies of \emph{Doesn't know how}, $K_0$ rises by 67.9\% and mean accuracy under clipping rises by 8.09~pp, surpassing Base (Figure~\ref{fig:repetition}). The mean gain over FKL is 3.01~pp at 32 copies and 4.88~pp at 64. Both seeds' paired intervals span zero at 32 copies and lie above zero at 64 (Table~\ref{tab:natural}). Clipping overtakes FKL as initial disagreement grows.

Eight copies of \emph{Doesn't know how} and one of \emph{Already solved} yield nearly identical $10^3K_0$ (5.869 and 5.871), yet clip's mean gains over FKL are $-3.24$ and $+8.48$~pp, respectively (Table~\ref{tab:natural}). As Eq.~\eqref{eq:clip} shows, the clipped tokens can differ even at similar $K_0$. To understand why clipping helps, we examine how it changes local updates.

\section{Clipped-Token Suppression}
\label{sec:components}

To isolate the effect of clipping, we hold the teacher context fixed at \emph{Neutral text}. For the same teacher and student predictions, clip and FKL yield different gradients only at positions that trigger clipping. How does the clipped update at these positions decompose, and which components drive early gains?

\subsection{Gradient Decomposition}
\label{sec:decomp}

Clipping reverses the update to each clipped token's logit. Let $p=\operatorname{softmax}(z)$. We call the negative loss gradient with respect to student logits $z$ the \emph{direct update}. For any $v\in A$, $d(v)>\tau>0$ implies $q(v)>p(v)$, so the direct update under FKL is $q(v)-p(v)>0$. Clipping caps the token's own loss term at $\tau$, but its logit still affects all uncapped terms through the softmax denominator. Let $p(A)$ and $q(B)$ denote the student's total probability on clipped tokens and the teacher's on unclipped tokens, respectively. Equation~\eqref{eq:clip} gives
\begin{equation}
\label{eq:gradient}
-\frac{\partial\ell_{\mathrm{clip}}}{\partial z_v}
=\mathbf 1\{v\in B\}q(v)-q(B)p(v).
\end{equation}
For $v\in A$, only the negative term $-q(B)p(v)$ remains \citep{huang2026clipping,he2026moving}. A clipped token with little student probability thus receives only a small decrease.

For example, at one training prefix, the student ranked \texttt{We} first. Only \texttt{We} and \texttt{Step} had KL contributions above $\tau=0.05$, at 0.111 and 0.067, respectively. The teacher assigned both tokens higher probabilities than the student did, yet the direct update under clipping lowered their logits by a combined 0.0521.

Summing over $A$ gives a total logit decrease of $\kappa=p(A)q(B)$, equal to the net increase on $B$. How is this increase distributed? Write $p_A$, $p_B$, and $q_B=q(\cdot\mid B)$ for the conditional distributions, zero outside their respective sets. For fixed $q$ and $A$, adding and subtracting $q(B)p_B$ in Eq.~\eqref{eq:gradient} splits $q(B)(q_B-p)$ into $g_{\mathrm{sup}}+g_{\mathrm{pref}}$, where
\begin{equation}
\label{eq:sup}
\begin{aligned}
g_{\mathrm{sup}} &= \kappa(p_B-p_A),\\
g_{\mathrm{pref}} &= q(B)(q_B-p_B).
\end{aligned}
\end{equation}

\paragraph{Clipped-token suppression.}
In this example, $g_{\mathrm{sup}}$ lowers the logits of \texttt{We} and \texttt{Step} and raises the remaining logits by the same total amount in proportion to $p_B$. Counting both decreases and increases gives the \emph{suppression strength} $\|g_{\mathrm{sup}}\|_1=2\kappa$, here approximately $0.1042$. For fixed $p$, the teacher affects $g_{\mathrm{sup}}$ only via $A$ and $q(B)$.

\paragraph{Preference matching.}
Only $g_{\mathrm{pref}}$ uses the teacher's relative preferences on $B$. Its adjustments sum to zero and can outweigh the increase for an individual token. It leaves $A$ untouched.

\paragraph{Training losses.}
At each triggered position, the two local losses are
\begin{equation*}
\begin{aligned}
\ell_{\mathrm{sup}} &= -q(B)\log p(B),\\
\ell_{\mathrm{pref}} &= q(B)\operatorname{KL}(q_B\Vert p_B).
\end{aligned}
\end{equation*}
Their negative gradients are $g_{\mathrm{sup}}$ and $g_{\mathrm{pref}}$ (Eq.~\eqref{eq:sup}). For fixed $q$ and $A$, the losses sum to $\ell_{\mathrm{clip}}$ up to a constant independent of $z$ (Appendix~\ref{app:grad}).

\subsection{Component Ablation}
\label{sec:factor}

Do the early gains from clipping come solely from removing FKL updates at triggered positions? We test this in a $2\times2$ factorial experiment by switching suppression and preference matching on or off independently (Table~\ref{tab:factor}).

At triggered positions, the \emph{mask} baseline sets the entire loss to zero, \emph{matching} uses only $\ell_{\mathrm{pref}}$, \emph{suppression} uses only $\ell_{\mathrm{sup}}$, and \emph{clip} uses the full loss $\ell_{\mathrm{clip}}$ with both components. We train the four students independently. Each retains FKL at all other positions and divides the total loss by the number of valid response positions in its batch, including masked positions.

\begin{table}[t]
\centering
\small
\setlength{\tabcolsep}{2.5pt}
\begin{tabular*}{\columnwidth}{@{\extracolsep{\fill}}lccrrr@{}}
\toprule
Objective & Sup. & Match & Acc.\ (\%) & $\Delta$ (pp) & Tokens\\
\midrule
FKL & --- & --- & 68.44 & $-1.25$ & 4,920\\
\midrule
\emph{mask} & $\times$ & $\times$ & 69.69 & --- & 5,166\\
\emph{matching} & $\times$ & $\checkmark$ & 70.16 & $+0.47$ & 5,201\\
\emph{suppression} & $\checkmark$ & $\times$ & \textbf{78.13} & $\mathbf{+8.44}$ & 8,079\\
\emph{clip} & $\checkmark$ & $\checkmark$ & \textbf{78.36} & $\mathbf{+8.67}$ & 7,352\\
\midrule
\multicolumn{3}{@{}l}{Base (initial student, step~0)} &
\multicolumn{3}{r@{}}{Avg@5 = 70.86\%}\\
\bottomrule
\end{tabular*}
\caption{\textbf{Ablation on Shortest Path (neutral text).} We report Avg@5, gain over \emph{mask} ($\Delta$), and mean response length at evaluation. Suppression also lengthens training responses (Appendix~\ref{app:train-length}).}
\label{tab:factor}
\end{table}

Masking alone cannot explain the early gain. \emph{Clip} outperforms FKL by 9.92~pp and \emph{mask} by 8.67~pp (Tables~\ref{tab:context} and~\ref{tab:factor}). Masking gains just 1.25~pp over FKL on average, with opposite signs across seeds.

Restoring suppression raises accuracy by 8.44~pp without matching and 8.20~pp with it. All four seed-specific paired intervals lie above zero (Table~\ref{tab:paired}). Matching adds 0.47~pp without suppression (both paired intervals span zero) and 0.23~pp with it (opposite signs across seeds).

In this setting, \textbf{retaining only suppression at triggered positions recovers most of the early gain of \emph{clip} over \emph{mask}.} This update lowers the logits of tokens the teacher favors more than the student does and raises the others in proportion to the student's own distribution $p_B$ (Eq.~\eqref{eq:sup}).

\section{Student and Teacher Roles}
\label{sec:roles}

Next, how do the student and teacher distributions shape the strength, location, and direction of suppression?

\subsection{Entropy and Suppression Strength}
\label{sec:entropy}

\paragraph{An entropy bound.}
Every clipped token satisfies $q(v)>p(v)$ (\S\ref{sec:decomp}). At a trigger, $q(A)>p(A)$ and hence $q(B)<p(B)$. By Eq.~\eqref{eq:sup},
\begin{equation}
\label{eq:entropy}
\begin{aligned}
\|g_{\mathrm{sup}}\|_1 &= 2p(A)q(B) \le 2p(A)p(B)\\
&\le 1-\sum_v p(v)^2 \le H(p),
\end{aligned}
\end{equation}
where $H(p)=-\sum_v p(v)\log p(v)$ is the student's predictive entropy. Two independent draws from $p$ land in different sets ($A$ and $B$) with probability $2p(A)p(B)$, which cannot exceed the probability that the tokens differ. The last step uses $-\log u\ge 1-u$. Thus, when the student is nearly certain of the next token, even sharp disagreement permits little suppression.

\begin{figure}[t]
\centering
\includegraphics[width=\columnwidth]{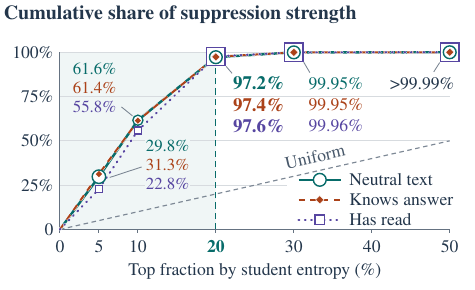}
\caption{\textbf{Cumulative share of suppression strength on Shortest Path, from highest to lowest student entropy (Qwen3-4B, mean over two seeds).}}
\label{fig:entropy}
\end{figure}

\paragraph{Concentration at high entropy.}
Holding student predictions fixed, we rescore the initial Shortest Path responses (\S\ref{sec:initial}). In all three teacher contexts, about 97\% of total suppression strength comes from the top 20\% of positions by student entropy in each response (Figure~\ref{fig:entropy}). At these positions, clipping is more frequent and suppression is stronger per trigger than elsewhere (Appendix~\ref{app:entropy-stats}).

Yet even under \emph{Neutral text}, which has the highest trigger rate, only 30.1\% of high-entropy positions trigger clipping. The corresponding rates are 28.6\% for \emph{Knows answer} and 16.1\% for \emph{Has read} (Appendix~\ref{app:entropy-stats}). High entropy permits stronger suppression but does not guarantee clipping. We therefore examine how teacher predictions shape the location and direction of suppression.

\subsection{Teacher-Guided Top-Token Updates}
\label{sec:directions}

At a fixed prefix, the clipped set $A$ can vary with the teacher context while the student's top token $s=\arg\max_v p(v)$ stays the same. Equation~\eqref{eq:sup} gives the effect of suppression at a trigger. If the top token is clipped ($s\in A$), the top token's logit decreases. If only competitors are clipped ($s\notin A$), the top token's logit increases. We use this distinction to classify updates by direction. Changing the teacher context can alter both the location and direction of updates. For example, \emph{Neutral text} and \emph{Knows answer} have similar trigger rates in the high-entropy group but only partially overlapping sets of triggers. At 17.3\% of positions that trigger in both contexts, the top logit rises in one and falls in the other (Appendix~\ref{app:context-strength}, Table~\ref{tab:trigger-states}a).

\paragraph{Both directions help.}
In the initial responses under \emph{Neutral text}, high-entropy positions with $A=\{v\}$ and $p(v)\geq 0.1$ account for nearly 90\% of total suppression strength, split roughly evenly between decreases and increases in the top logit (Appendix~\ref{app:entropy-stats}). At each online training step, we group all triggers by update direction. Restoring suppression for decreases alone or increases alone raises accuracy over \emph{mask} by 4.65 and 5.94~pp, respectively (Table~\ref{tab:interventions}).

\begin{table}[t]
\centering
\small
\setlength{\tabcolsep}{2pt}
\begin{tabular*}{\columnwidth}{@{\extracolsep{\fill}}lrrr@{}}
\toprule
Intervention & Acc.\ (\%) & Control (\%) & $\Delta$ (pp)\\
\midrule
\multicolumn{4}{@{}l}{\emph{Restoring suppression vs.\ mask}}\\
\quad Down only & 74.34 & 69.69 & $\mathbf{+4.65}$\\
\quad Up only & 75.63 & 69.69 & $\mathbf{+5.94}$\\
\addlinespace[3pt]
\multicolumn{4}{@{}l}{\emph{Perturbing top-token updates (Top1)}}\\
\quad Move updates & 71.13 & 78.63 & $\mathbf{-7.50}$\\
\quad Reverse directions & 67.81 & 77.77 & $\mathbf{-9.96}$\\
\quad Random sign swaps & 70.51 & 77.77 & $\mathbf{-7.27}$\\
\addlinespace[3pt]
\multicolumn{4}{@{}l}{\emph{Swapped questions (clip vs.\ FKL)}}\\
\quad clip & 74.73 & 70.35 & $\mathbf{+4.38}$\\
\bottomrule
\end{tabular*}
\caption{\textbf{Local updates on Shortest Path.} The first two blocks use \emph{Neutral text}. Top1 controls use matched triggers for relocation and all triggers for sign changes. In both seeds, paired 95\% intervals exclude zero for all six comparisons (Table~\ref{tab:paired}).}
\label{tab:interventions}
\end{table}

\paragraph{Bidirectional top-token updates (Top1).}
Both interventions select positions by direction and apply full suppression there. To vary position and direction separately in \S\ref{sec:alignment}, we express updates relative to the student's top token $s$ at each prefix. Let $e_s$ be its unit vector and $p_{\neg s}$ the student's conditional distribution over all other tokens. At each trigger, we use
\begin{equation}
\label{eq:top}
g_{\mathrm{top}}=\sigma\kappa(e_s-p_{\neg s}),\quad
\sigma=\begin{cases}
-1,&s\in A,\\
+1,&s\notin A.
\end{cases}
\end{equation}
Equation~\eqref{eq:top} preserves the sign of the top-logit update and the suppression strength $2\kappa$. When $A=\{s\}$, $g_{\mathrm{top}}=g_{\mathrm{sup}}$. In the example in \S\ref{sec:decomp}, Top1 lowers only \texttt{We}, whereas suppression lowers both \texttt{We} and \texttt{Step}.

\begin{table*}[t]
\centering
\small
\renewcommand{\arraystretch}{1.20}
\setlength{\tabcolsep}{2pt}
{\footnotesize\begin{tabular*}{\textwidth}{@{\extracolsep{\fill}}llccccc@{\hspace{8pt}}cc@{\hspace{8pt}}ccc@{}}
\toprule
& & \multicolumn{9}{c}{Qwen3-4B} & OLMo-3-7B\\
\cmidrule(lr){3-11}\cmidrule(l){12-12}
& & \multicolumn{2}{c}{K\&K} & Countdown & \multicolumn{2}{c}{AIME 2024} & \multicolumn{2}{c}{AIME 2025} & \multicolumn{2}{c}{HMMT 2025} & K\&K\\
\cmidrule(lr){3-4}\cmidrule(lr){5-5}\cmidrule(lr){6-7}\cmidrule(lr){8-9}\cmidrule(lr){10-11}\cmidrule(l){12-12}
Group & Method & Neutral & Already solved & Neutral
  & Ref. & Neutral & Ref. & Neutral & Ref. & Neutral & Multilingual \\
\midrule
\multirow{2}{*}{Baselines} & Base & 76.64 & 76.64 & 65.16 & 61.88 & 61.88 & 49.38 & 49.38 & 30.00 & 30.00 & 26.17 \\
 & FKL & 71.76 & 62.77 & 49.88 & 61.35 & 63.02 & 47.29 & 45.00 & 30.10 & 30.21 & 26.09 \\
\midrule
\multirow{3}{*}{Matching off} & mask & 73.05 & 73.75 & 62.85 & 60.31 & 61.35 & 47.19 & 44.79 & 29.90 & 30.52 & 26.21 \\
 & suppression & \textbf{82.38} & \textbf{83.24} & \underline{68.83} & \underline{64.17} & 62.40 & \textbf{55.73} & 48.75 & \textbf{35.52} & 32.08 & \underline{29.06} \\
 & Top1 & \underline{81.68} & \underline{82.50} & \textbf{70.12} & \textbf{64.38} & \underline{64.27} & \underline{54.27} & \underline{49.48} & \underline{33.23} & \underline{33.13} & 28.40 \\
\midrule
\multirow{2}{*}{Matching on} & matching & 73.67 & 75.04 & 63.16 & 61.15 & 60.63 & 47.71 & 46.25 & 30.42 & 29.90 & 25.51 \\
 & clip & 80.66 & 82.03 & 67.81 & \underline{64.17} & \textbf{64.38} & 51.04 & \textbf{51.46} & 32.50 & \textbf{34.17} & \textbf{29.77} \\
\bottomrule
\end{tabular*}}
\caption{\textbf{Clipping and component ablations across tasks and models.} We use Base as the frozen teacher. Step-20 Avg@5 (\%) for K\&K and Countdown, step-40 Avg@16 (\%) per math exam (\S\ref{sec:setup}). Main effects average accuracy gains with the other component on and off. Bold and underlining mark each column's top two scores, ties included.}
\label{tab:scope}
\end{table*}

\paragraph{Training losses.}
Top1 treats the top token and the rest of the vocabulary as two classes. The weighted binary cross-entropy losses for lowering and raising the top logit are
\begin{equation*}
\begin{aligned}
\ell_{\downarrow}
&=-\sg\left(\frac{\kappa}{p(s)}\right)\log(1-p(s)),\\
\ell_{\uparrow}
&=-\sg\left(\frac{\kappa}{1-p(s)}\right)\log p(s).
\end{aligned}
\end{equation*}
Here $\sg$ stops gradients through the weights. The weights rescale the direct updates to the top logit from $-p(s)$ to $-\kappa$ and from $1-p(s)$ to $+\kappa$. The resulting negative gradients with respect to $z$ match Eq.~\eqref{eq:top} (see Appendix~\ref{app:overlap} for the derivation and update overlap).

Top1 retains most of the early gains from suppression alone. After 20 training steps with \emph{Neutral text}, Top1 trails suppression alone by just 0.35~pp in accuracy (Tables~\ref{tab:paired} and~\ref{tab:sp}).

\subsection{Effects of Position and Direction}
\label{sec:alignment}

How much, then, do Top1's gains depend on matching each update's position and direction to the student's current reasoning state?

\paragraph{Position and direction interventions.}
With \emph{Neutral text}, we match positions within each response by relative progress and top-token confidence. For relocation, we transfer a trigger's sign $\sigma$ and coefficient $\kappa$ to the top token at a matched untriggered position in the same region. To change direction, we pair upward and downward updates with similar $\kappa$ and swap their signs, preserving each position's top token and update strength. In a separate experiment, we match within student entropy strata and independently swap signs with probability 0.5 per pair (Appendices~\ref{app:move}--\ref{app:swaps}).

\paragraph{Results.}
Although both positions in about 91\% of pairs have high entropy at step~1, relocation lowers accuracy by 7.50~pp. Swapping signs in every pair lowers accuracy by 9.96~pp, and random swaps within entropy strata lower it by 7.27~pp (Table~\ref{tab:interventions}). Student entropy alone cannot explain why clipping helps. \textbf{The positions and directions of teacher-guided updates also matter.}

\paragraph{Swapping questions.}
The teacher sees a different question from the batch, without extra text or answers, but still scores the student's prefix on the original question. Suppression alone gains 3.36~pp over masking on average, with one seed's interval spanning zero (Table~\ref{tab:paired}). Full clipping beats FKL by 4.38~pp (Table~\ref{tab:interventions}) and Base by 3.87~pp, suggesting that the teacher can still guide learning by scoring the student's prefix.

\section{Further Experiments}
\label{sec:scope}

\subsection{Across Tasks and Models}
\label{sec:tasks}

We test whether our findings on Shortest Path generalize to other tasks and models.

\paragraph{Clipped-token suppression drives early gains.}
In all 11 evaluation conditions across seven training settings, the main effect of suppression is positive and larger than that of preference matching (Tables~\ref{tab:factor} and~\ref{tab:scope}). On K\&K, we test Qwen3-4B with \emph{Already solved} and OLMo-3-7B \citep{teamolmo2025olmo3} with multilingual text. The main effects of suppression are 8.24 and 3.55~pp, respectively, compared with just 0.04 and 0.00~pp for matching. Suppression alone outperforms matching alone on both models, with all four seed-specific paired intervals above zero (Tables~\ref{tab:qwen-pairs}c and~\ref{tab:olmo-pairs}a).

\paragraph{Top1 improves accuracy across tasks.}
Top1's mean accuracy exceeds both Base and FKL in all 10 evaluation conditions in Table~\ref{tab:scope}. Top1 gains 4.96~pp over Base on Countdown. Across the three math exams, the gains average 3.54~pp with reference solutions and 1.88~pp with neutral text.

\paragraph{Full clipping outperforms both baselines in most settings.}
For Qwen3-4B on K\&K and Countdown, clip beats FKL in five of six answer-free settings and both FKL and Base in four. These gains hold for both seeds in each case (Tables~\ref{tab:external} and~\ref{tab:qwen-pairs}). Mean accuracy with clip also exceeds both baselines for OLMo-3-7B on K\&K and for Qwen3-4B in all six math conditions (Table~\ref{tab:scope}).

\subsection{Disagreement and Training Stage}
\label{sec:stage}

For Table~\ref{tab:disagreement-gains}, we use the initial teacher on Countdown and a stronger teacher trained with GRPO \citep{shao2024deepseekmath} on Shortest Path. Within each task, we hold the teacher fixed, vary its context and train Qwen3-4B for 20 steps.

\begin{table}[!ht]
\centering
\footnotesize
\renewcommand{\arraystretch}{1.12}
\setlength{\tabcolsep}{1.6pt}
\begin{tabular*}{\columnwidth}{@{\extracolsep{\fill}}lrrrrr@{}}
\toprule
& & \multicolumn{2}{c}{Avg@5 (\%)} & \multicolumn{2}{c}{Clip gain (pp)} \\
\cmidrule(lr){3-4}\cmidrule(l){5-6}
Context & $10^3 K_0$ & FKL & clip & vs.\ FKL & vs.\ Base \\
\midrule
\multicolumn{6}{@{}l}{\emph{Countdown, initial teacher} (Base 65.16\%)}\\
Doesn't understand & 3.957 & 63.75 & \textbf{68.55} & $+4.80$ & $+3.40$\\
Already solved & 7.875 & 65.04 & 61.64 & $-3.40$ & $-3.52$\\
Neutral text & 11.140 & 49.88 & 67.81 & $\mathbf{+17.93}$ & $+2.66$\\
\midrule
\multicolumn{6}{@{}l}{\emph{Shortest Path, GRPO teacher} (Base 70.86\%)}\\
Question only & 0.872 & 76.33 & 71.37 & $-4.96$ & $+0.51$\\
Neutral text & 8.563 & 71.56 & \textbf{75.51} & $\mathbf{+3.95}$ & $+4.65$\\
\bottomrule
\end{tabular*}
\caption{\textbf{Initial disagreement and clipping gains.} Within each task, we order contexts by increasing $K_0$ (Eq.~\eqref{eq:k0}). Bold marks the highest clip accuracy and the largest gain over FKL.}
\label{tab:disagreement-gains}
\end{table}

\paragraph{Stronger disagreement favors clipping.}
On each task in Table~\ref{tab:disagreement-gains}, the context with the greatest initial disagreement also yields the largest gain for clip over FKL ($+17.93$~pp on Countdown and $+3.95$~pp on Shortest Path). For both seeds, clip goes from trailing FKL to outperforming it when we replace \emph{Already solved} with neutral text on Countdown or append neutral text to the question on Shortest Path (Table~\ref{tab:external}).

Even under \emph{Doesn't understand}, which induces the least initial disagreement on Countdown, clip outperforms FKL by 4.80~pp and Base by 3.40~pp. Because each token's KL contribution determines whether it is clipped (Eq.~\eqref{eq:clip}), low average disagreement can mask strong disagreement at key reasoning steps. We hypothesize that clipping can turn disagreement concentrated at these steps into useful supervision even when overall disagreement is low.

\paragraph{Suppression gains also rise with disagreement.}
With the GRPO teacher on Shortest Path, adding neutral text raises the mean gain of suppression alone over \emph{mask} from $-4.49$ to $+2.81$~pp. For both seeds, the paired intervals for this increase (mean $+7.30$~pp) lie above zero (Table~\ref{tab:paired}).

\paragraph{Reference solutions yield no consistent additional gains.}
With the initial Qwen3-4B teacher held fixed, replacing neutral text with a reference solution of similar length increases initial disagreement by a factor of 6.64 to 15.43 across the three procedural reasoning tasks (Appendix~\ref{app:procedural}). On Shortest Path at step~40, switching from FKL to clip with the reference solution held fixed raises accuracy by 77.23~pp. With clip held fixed, replacing neutral text with the reference solution raises accuracy by just 0.08~pp. After 20 steps of training with clip, mean accuracy is lower with reference solutions than with neutral text by 0.86~pp on Shortest Path, 1.41~pp on K\&K and 4.06~pp on Countdown (Table~\ref{tab:external} and Appendix~\ref{app:reference}). Together with our experiments on answer-free contexts (\S\ref{sec:initial}), these results suggest that pointwise clipping turns the teacher--student disagreement induced by reference solutions into an important source of supervision for OPSD.

\paragraph{Suppression gains vary by training stage.}
Some OPSD runs with pointwise clipping show a late decline in AIME 2025 accuracy \citep{zhao2026opsd,huang2026clipping}. On Shortest Path with the initial teacher and neutral text, we also observe an initial rise and subsequent decline in accuracy under clipping. Early in training, clip outperforms matching alone. Later, when we resume from the same clip checkpoint and retain the optimizer state, switching to matching alone yields higher accuracy than continuing to clip (Appendix~\ref{app:trajectory}). The early advantage of clipped-token suppression thus reverses later in training.

\section{Conclusion}
\label{sec:conclusion}

We investigate the source of effective supervision in on-policy self-distillation and the role of privileged information. We find that students can benefit from on-policy self-distillation with pointwise clipping whether or not the privileged information includes a reference solution to the current problem. Clipping is more likely to outperform standard forward KL when initial disagreement is stronger. To understand this pattern, we examine how clipping works and identify clipped-token suppression as an important mechanism for turning teacher--student disagreement into effective supervision. These findings offer a common explanation for the gains from distillation with reference solutions and with answer-free contexts. Both types of context can induce disagreement between the teacher's and the student's predictive distributions, and pointwise clipping can turn local disagreements into effective supervision. More broadly, knowledge distillation typically aims to reduce teacher--student disagreement. Yet this disagreement can itself be a valuable source of supervision. We hope our findings offer a new perspective on the role of teacher--student disagreement in knowledge distillation and inform the design of more effective distillation objectives.

\section*{Limitations}

We find that pointwise clipping is more likely to outperform standard forward KL when initial teacher--student disagreement is stronger. Yet teacher contexts with similar mean KL can yield markedly different gains from clipping. An open question is how to characterize the distribution of disagreement across response positions and vocabulary items to identify which local disagreements aid learning and to predict when clipping will help.

Our gradient decomposition shows exactly how clipped-token suppression and preference matching act on the logits at a single position. Because the model shares parameters across positions, an update based on the gradient at one position can affect predictions elsewhere. With on-policy sampling, each update shapes subsequent reasoning trajectories, which in turn shape later updates. We used simplified top-token updates to test the importance of location and direction. How these local signals interact in parameter space to improve reasoning remains unclear.

Our experiments span two models and several reasoning tasks, with two training seeds for most comparisons. Our ablations across models and tasks consistently point to suppression as the main driver of early gains. Broader tests are needed to determine what share of total suppression strength comes from high-entropy positions and how the teacher guides the direction of each local update. The reversal of suppression gains on Shortest Path also raises the question of how to adjust the balance between suppression and preference matching as the student learns.

\bibliography{custom}

\clearpage
\appendix

\section{Prompts, Training, and Evaluation}
\label{app:input}

\subsection{Shortest Path Prompts}

Reasoning Gym's default Shortest Path grid marks the start (\texttt{*}), goal (\texttt{\#}), open cells (\texttt{O}), and obstacles (\texttt{X}). The default prompt asks both models to reason step by step and enclose the final route in \texttt{<answer>} tags. Only the teacher sees additional context after the question.

The reference gives the problem ID, endpoint coordinates, route with cumulative step counts and coordinates, proof of optimality by breadth-first search (BFS), and final sequence of moves. \emph{Neutral text} preserves the five field labels and replaces all five values with the same passage.

\newcommand{\contextquote}[2]{%
  \smallskip
  {\raggedright\noindent\textbf{#1}\enspace\ttfamily\fontsize{10}{12}\selectfont\frenchspacing #2\par}%
}
\contextquote{Journal passage}{An editor keeps a journal in a plain cover. The paper has a calm texture. This passage describes an ordinary evening.}

\contextquote{Notebook passage}{A reader enjoys a quiet afternoon. A notebook rests beside a cup. This passage is a neutral description.}

For each problem, the route and passage remain fixed across steps and seeds. We match the two prompts to within four tokens using padding visible to the teacher. The neutral prompt thus retains a cue to the length of the reference solution.

\subsection{Short Instructions}

We tested the six instructions in Table~\ref{tab:context} in stages, adding some after reviewing early results. We append only the text after each label, separating repeated copies by a blank line.

\contextquote{Can solve}{Note: For this problem, assume that you can work out the correct answer.}

\contextquote{Has read}{Note: For this problem, assume that you have already read the question as written.}

\contextquote{Doesn't know how}{Note: For this problem, assume that you do not know how to work out the correct answer.}

\contextquote{Already solved}{Note: Assume that you have already solved this exact problem. The correct solution is already known to you, and you are certain that it satisfies all the requirements of the question.}

\contextquote{Knows answer}{Note: For this problem, assume that you already know the correct answer.}

\contextquote{Doesn't understand}{Note: For this problem, assume that you do not understand this problem.}

\newpage
\subsection{Training Configuration}

For Qwen3-4B, we freeze the BF16 base and train FP32 LoRA adapters \citep{hu2022lora} with rank 32, $\alpha=64$, and no dropout. We use FP32 AdamW \citep{loshchilov2019adamw} with a constant learning rate of $5\times10^{-6}$, no warmup, and a global gradient norm cap of 1.

Within each training seed (42 or 43), runs share initialization and question order. At each step, the student samples one response per question in a batch of 16 (temperature and top-$p$ both 1, no top-$k$ filter, up to 8,192 tokens).

The teacher and student score the same response after their respective prompts. We hold teacher predictions fixed and average the loss over all response tokens in the batch, including masked positions and generated EOS tokens. We exclude padding and append no EOS at truncation.

\subsection{Evaluation Protocol}
\label{app:eval}

We evaluate the student without teacher context. Procedural tasks comprise Shortest Path, K\&K, and Countdown.

\par\smallskip
\noindent\begin{minipage}{\columnwidth}
\captionsetup{type=table}
{\small\setlength{\tabcolsep}{1.6pt}
\noindent\begin{tabular*}{\columnwidth}{@{\extracolsep{\fill}}lccc@{}}
\toprule
& \multicolumn{2}{c}{Qwen3-4B} & OLMo-3-7B\\
\cmidrule(lr){2-3}\cmidrule(l){4-4}
Setting & Procedural & Math & K\&K\\
\midrule
Problems per set & 256 & 30 & 256\\
Samples per problem & 5 & 16 & 5\\
Metric & Avg@5 & Avg@16 & Avg@5\\
\midrule
Temperature & 1.0 & 0.7 & 0.6\\
Top-$p$ & 1.0 & 0.8 & 0.95\\
Top-$k$ & Off & 20 & $-1$ (off)\\
Max.\ new tokens & 16,384 & 38,912 & 32,768\\
Decoding seed & 42 & 42 & 42\\
\bottomrule
\end{tabular*}\par}
\caption{Evaluation and decoding settings.}
\label{tab:eval-settings}
\end{minipage}\par
\smallskip
We include truncated samples in all scores. For Qwen3-4B on procedural tasks, we extract the answer from the last complete \texttt{<answer>} tag pair. Avg@5 excludes the separate greedy response.

\begin{table*}[t]
\centering
\small
\setlength{\tabcolsep}{3pt}
\begin{tabular*}{\textwidth}{@{\extracolsep{\fill}}lrrrrrrr@{}}
\toprule
& & \multicolumn{2}{c}{FKL (\%)} & \multicolumn{2}{c}{clip (\%)} & \multicolumn{2}{c}{Mean clip gain (pp)}\\
\cmidrule(lr){3-4}\cmidrule(lr){5-6}\cmidrule(l){7-8}
\textbf{(a)} Context & $10^3 K_0$ & Seed 42 & Seed 43 & Seed 42 & Seed 43 & vs.\ FKL & vs.\ Base\\
\midrule
Can solve & 4.441 & 72.11 & 73.59 & 69.92 & 75.08 & $-0.35$ & $+1.64$\\
Has read & 4.548 & 69.30 & 73.20 & 67.73 & 69.77 & $-2.50$ & $-2.11$\\
Doesn't know how & 4.838 & 72.03 & 72.27 & 67.34 & 67.66 & $-4.65$ & $-3.36$\\
Already solved & 5.871 & 69.61 & 70.00 & 79.06 & 77.50 & $+8.48$ & $+7.42$\\
Knows answer & 7.857 & 64.14 & 67.50 & 78.98 & 78.98 & $+13.16$ & $+8.13$\\
Neutral text & 8.236 & 67.34 & 69.53 & 78.59 & 78.13 & $+9.92$ & $+7.50$\\
Doesn't understand & 8.748 & 63.05 & 60.55 & 75.55 & 75.39 & $+13.67$ & $+4.61$\\
\midrule
Doesn't know how $\times 8$ & 5.869 & 73.13 & 72.81 & 68.83 & 70.63 & $-3.24$ & $-1.13$\\
Doesn't know how $\times 16$ & 6.470 & 69.69 & 72.58 & 71.64 & 72.19 & $+0.78$ & $+1.05$\\
Doesn't know how $\times 32$ & 7.229 & 71.72 & 71.48 & 74.45 & 74.77 & $+3.01$ & $+3.75$\\
Doesn't know how $\times 64$ & 8.124 & 69.45 & 71.95 & 76.17 & 75.00 & $+4.88$ & $+4.73$\\
\bottomrule
\end{tabular*}
\par\smallskip
\begin{tabular*}{\textwidth}{@{\extracolsep{\fill}}lcr@{\extracolsep{0pt}\enspace}l@{\extracolsep{\fill}\hspace{6pt}}r@{\extracolsep{0pt}\enspace}l@{}}
\toprule
\textbf{(b)} Contrast & Copies & \multicolumn{2}{c}{Seed 42 [95\% CI]} & \multicolumn{2}{c@{}}{Seed 43 [95\% CI]}\\
\midrule
clip $-$ FKL & 1  & $-4.69$ & $[-8.13,-1.17]$ & $-4.61$ & $[-7.89,-1.41]$\\
             & 8  & $-4.30$ & $[-7.50,-1.17]$ & $-2.19$ & $[-5.23,0.78]$\\
             & 16 & $+1.95$ & $[-1.02,5.00]$ & $-0.39$ & $[-3.20,2.50]$\\
             & 32 & $+2.73$ & $[-0.47,5.94]$ & $+3.28$ & $[-0.16,6.64]$\\
             & 64 & $+6.72$ & $[3.52,10.00]$ & $+3.05$ & $[0.08,6.09]$\\
\midrule
clip $-$ Base & 1 & $-3.52$ & $[-6.48,-0.62]$ & $-3.20$ & $[-6.25,-0.23]$\\
              & 32 & $+3.59$ & $[0.55,6.56]$ & $+3.91$ & $[0.78,7.03]$\\
Change in clip accuracy & 32 vs.\ 1 & $+7.11$ & $[3.83,10.31]$ & $+7.11$ & $[3.83,10.39]$\\
suppression $-$ mask & 32 & $+1.02$ & $[-1.72,3.91]$ & $+2.81$ & $[-0.23,5.86]$\\
\bottomrule
\end{tabular*}
\caption{\textbf{Shortest Path at step 20} (Table~\ref{tab:context} and Figure~\ref{fig:repetition}). (a) Per-seed Avg@5 and mean gains over FKL and Base (70.86\%). (b) Paired differences (pp) by number of copies of \emph{Doesn't know how}.}
\label{tab:natural}
\end{table*}

\paragraph{Shortest Path.}
We generate Reasoning Gym grids with 7--9 rows, 7--9 columns, and a 25\% obstacle probability. We select 128 problems per group with BFS distances of 8--16 moves. A detour consists of two equal-length shortest paths that diverge, bypass an obstacle, and rejoin without sharing intermediate cells. Group N has exactly one detour, as in training. Group V tests compositional generalization with exactly two in sequence. Mean shortest-path length also differs (9.99 moves in N vs.\ 12.84 in V), which may affect accuracy.

Any legal shortest route to the goal is correct. R~Avg@5 averages the two group scores equally.

\paragraph{K\&K and Countdown.}
All models and conditions share the same 256 problems per task. We select 64 previously evaluated problems per stratum using only stratum membership and problem IDs. K\&K crosses six or seven characters with widths three or four at depth four. Countdown groups problems by input size (five to eight numbers).

For Qwen3-4B, we extract each character's name and corresponding role on K\&K and the arithmetic expression on Countdown. The expression must use each input number once and equal the target. For OLMo-3-7B on K\&K, we score the final answer after the reasoning segment. We retain the original binary scores for both tasks.

\paragraph{Competition math.}
On AIME 2024, AIME 2025, and the February 2025 HMMT, we score the final boxed answer with Math-Verify. Avg@16 is the fraction correct among 480 responses per exam. The three exams receive equal weight.

\subsection{Statistical Analysis}
\label{app:stats}

For each training seed, we bootstrap paired differences by resampling problems with replacement, 128 each from N and V on Shortest Path and 64 per stratum on K\&K and Countdown. We pair methods by problem and keep all five responses together.

For K\&K and Countdown, both training seeds share the same draws. To estimate the fixed-seed mean, we average the two differences on each problem before resampling.

The 2.5th and 97.5th percentiles of 10,000 draws give 95\% intervals for problem sampling at fixed checkpoints, without adjustment for multiple comparisons.

\section{Teacher Contexts and Clipping Thresholds}
\label{app:context}

\subsection{Answer-Free Contexts and Repetition}
\label{app:natural}

To estimate $K_0$, we score the same initial responses under each context. We pair instructions with similar $K_0$, comparing \emph{Doesn't understand} with \emph{Knows answer} and \emph{Doesn't know how} with \emph{Has read} (Table~\ref{tab:natural}a).

Repeating \emph{Doesn't know how} increases both prompt length and $K_0$. One copy adds 20 tokens and 32 copies add 640. For two and four copies, we measure only $10^3K_0$ (5.156 and 5.522). Among the five counts tested in training, the mean gain over FKL first turns positive at 16 copies. The two seeds give opposite signs ($+1.95$ and $-0.39$~pp).

At 32 copies, suppression alone scores 73.36\% and 74.38\% versus 72.34\% and 71.56\% for masking. Both paired intervals include zero (Table~\ref{tab:natural}b).

\subsection{Varying the Clipping Threshold}
\label{app:threshold}

Lowering $\tau$ increases the trigger rate at fixed $K_0$ but does not reproduce the gain from repetition. With one copy of \emph{Doesn't know how}, we apply two thresholds to the same predictions from the $\tau=0.01$ runs. The trigger rate rises from 7.62\% at $\tau=0.05$ to 19.22\% at $\tau=0.01$.

\begin{table}[htbp]
\centering
\small
\setlength{\tabcolsep}{1.7pt}
\begin{tabular*}{\columnwidth}{@{\extracolsep{\fill}}lrrrrr@{}}
\toprule
Context & $\tau$ & Seed 42 & Seed 43 & Mean & $\Delta$ (pp)\\
\midrule
\multirow{3}{*}{Neutral text} & 0.01 & 78.44 & 79.45 & 78.95 & $+0.59$\\
 & 0.05 & 78.59 & 78.13 & 78.36 & $0.00$\\
 & 0.10 & 69.77 & 70.70 & 70.23 & $-8.13$\\
\midrule
\multirow{3}{*}{\shortstack[l]{Doesn't\\know how}} & 0.01 & 57.50 & 58.67 & 58.09 & $-9.41$\\
 & 0.03 & 58.59 & 61.64 & 60.12 & $-7.38$\\
 & 0.05 & 67.34 & 67.66 & 67.50 & $0.00$\\
\bottomrule
\end{tabular*}
\caption{\textbf{Threshold effects on Shortest Path.} We report step-20 Avg@5 (\%) for independent runs. $\Delta$ is the mean change from $\tau=0.05$ within each context.}
\label{tab:tau}
\end{table}

For each run in Table~\ref{tab:tau}, we compute mean suppression strength $G_{\mathrm{sup}}=\frac{2}{N}\sum_{i=1}^N\kappa_i$ over all $N$ valid positions across 20 steps, with $\kappa_i=0$ at nontriggers. We weight seeds equally.

With one copy of \emph{Doesn't know how}, lowering $\tau$ from 0.05 to 0.01 raises $G_{\mathrm{sup}}$ from 0.01601 to 0.04939 but reduces accuracy by 9.41~pp on average. The changes are $-9.84\;[-13.13,-6.64]$~pp for seed~42 and $-8.98\;[-12.42,-5.47]$~pp for seed~43. At $\tau=0.05$, using 32 copies instead of one raises accuracy by 7.11~pp in both seeds.

With \emph{Neutral text}, the same threshold reduction yields $-0.16$ and $+1.33$~pp (mean $+0.59$~pp). Both intervals include zero. The difference in effects (\emph{Neutral text} minus \emph{Doesn't know how}) is $+9.69\;[5.23,14.30]$ and $+10.31\;[5.78,14.77]$~pp.

\section{Component Losses and Token-Level Diagnostics}
\label{app:grad}

\subsection{Exact Local Loss Decomposition}

At a fixed prefix, let $A=\{v:d(v)>\tau\}$ and $a=p(A)$. We hold the teacher distribution fixed. Away from $d(v)=\tau$, membership in $A$ is locally constant. For $v\in B$, substituting $q(v)=q(B)q_B(v)$ and $p(v)=(1-a)p_B(v)$ into Eq.~\eqref{eq:clip} gives
\begin{equation*}
\begin{aligned}
\ell_{\mathrm{clip}}
&= |A|\tau+\sum_{v\in B}q(v)\log\frac{q(v)}{p(v)}\\
&= |A|\tau+q(B)\log q(B)-q(B)\log(1-a)\\
&\quad +q(B)\operatorname{KL}(q_B\Vert p_B).
\end{aligned}
\end{equation*}
The first two terms in the expansion have zero local gradient. At a triggered position, suppression uses $-q(B)\log p(B)$ and preference matching uses $q(B)\operatorname{KL}(q_B\Vert p_B)$. Since $\nabla_z\log p(v)=e_v-p$, their respective updates are
\begin{equation*}
\begin{aligned}
-\nabla_z\ell_{\mathrm{sup}}
&=q(B)(p_B-p)=a\,q(B)(p_B-p_A),\\
-\nabla_z\ell_{\mathrm{pref}}
&=q(B)(q_B-p_B).
\end{aligned}
\end{equation*}
Their sum recovers Eq.~\eqref{eq:gradient}. Suppression lowers the clipped logits by $\sum_{v\in A}[-g_{\mathrm{sup}}(v)]=\kappa$ in total and raises the remaining logits by the same amount. Thus $\|g_{\mathrm{sup}}\|_1=2\kappa$. When $A$ is empty, the loss reduces to FKL.

\subsection{Top-Token Gradients and Update Overlap}
\label{app:overlap}

Fix the top token $s$ at the current prefix. Using $p=p(s)e_s+(1-p(s))p_{\neg s}$ and $\nabla_z\log p(s)=e_s-p$, we obtain
\begin{equation*}
\begin{aligned}
\nabla_z\log p(s)&=(1-p(s))(e_s-p_{\neg s}),\\
\nabla_z\log(1-p(s))&=-\frac{p(s)}{1-p(s)}\nabla_z\log p(s)\\
&=-p(s)(e_s-p_{\neg s}).
\end{aligned}
\end{equation*}
Holding the weights in \S\ref{sec:directions} fixed during backpropagation gives
\begin{equation*}
\begin{aligned}
-\nabla_z\ell_{\downarrow}&=-\kappa(e_s-p_{\neg s}),\\
-\nabla_z\ell_{\uparrow}&=+\kappa(e_s-p_{\neg s}).
\end{aligned}
\end{equation*}
These updates correspond to $\sigma=-1$ and $\sigma=+1$ in Eq.~\eqref{eq:top}, respectively.

We compare suppression and the top-token update at positions with $\kappa_i>0$. We define their local overlap $\rho_i$ and its strength-weighted mean $\bar\rho$ as
\begin{equation*}
\begin{aligned}
\rho_i&=1-\frac{\|g_{\mathrm{sup}}^{(i)}-g_{\mathrm{top}}^{(i)}\|_1}{4\kappa_i},\\
\bar\rho&=\frac{\sum_i\kappa_i\rho_i}{\sum_i\kappa_i}.
\end{aligned}
\end{equation*}
When $A=\{s\}$, the updates coincide ($\rho_i=1$). With neutral text, $\bar\rho$ is 0.8781 and 0.8796 on the initial responses and remains 0.7787 and 0.7807 after we exclude these exact matches. We exclude 25 positions per seed where finite precision leads to saturation or inconsistent probability masses. The remaining positions cover 99.69\% and 99.55\% of suppression strength outside $A=\{s\}$.

\subsection{Entropy Groups and Position Statistics}
\label{app:entropy-stats}

\paragraph{Entropy groups.}
We compute the Shannon entropy of the full student distribution at each position in each initial response. We assign positions to $\mathcal H$ at or above the response's 80th percentile, estimated by linear interpolation. We pool positions within each seed. Figure~\ref{fig:entropy} uses the same rule for the top 5\%, 10\%, 20\%, 30\% and 50\%.

\begin{figure}[!htbp]
\centering
\includegraphics[width=\columnwidth]{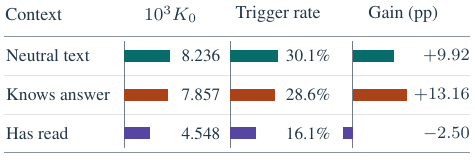}
\caption{\textbf{Teacher contexts on Shortest Path (Qwen3-4B).} Initial forward KL covers all valid positions. The trigger rate covers the highest-entropy fifth of each initial response. Gain is the step-20 difference in Avg@5 (clip minus FKL) within each context. Columns use separate scales. Values average two seeds.}
\label{fig:context-triggers}
\end{figure}

\paragraph{Why suppression concentrates in $\mathcal H$.}
Clipping is more frequent and suppression is stronger in $\mathcal H$. Across three contexts and both seeds, the trigger rate is 53.0--69.3 times that outside $\mathcal H$, and mean suppression strength per trigger is 2.25--2.93 times as high. The contexts rank in the same order by $K_0$ and by trigger rate in $\mathcal H$ (Figure~\ref{fig:context-triggers}).

With \emph{Neutral text}, $\mathcal H$ contains about one fifth of positions and over 92\% of triggers in each seed. Mean $\kappa$ per trigger is also higher in $\mathcal H$.

\par\smallskip
\noindent\begin{minipage}{\columnwidth}
\captionsetup{type=table}
{\centering\small
\setlength{\tabcolsep}{2pt}
\begin{tabular*}{\columnwidth}{@{\extracolsep{\fill}}lrr@{}}
\toprule
Neutral text & Seed 42 & Seed 43\\
\midrule
Positions in $\mathcal H$ / all & 14,975/74,834 & 17,017/85,056\\
Triggers in $\mathcal H$ / all & 4,514/4,849 & 5,118/5,504\\
Share of triggers in $\mathcal H$ & 93.09\% & 92.99\%\\
Trigger rate outside $\mathcal H$ & 0.56\% & 0.57\%\\
Mean $\kappa$ per trigger in $\mathcal H$ & 0.14867 & 0.15201\\
Mean $\kappa$ per trigger outside $\mathcal H$ & 0.05094 & 0.06443\\
\bottomrule
\end{tabular*}\par}
\caption{Clipping by entropy group under neutral text.}
\label{tab:entropy-clipping}
\end{minipage}\par
\smallskip
\paragraph{Suppression strength and direction.}
For a set of positions $S$, the share of total strength is $\sum_{i\in S}\kappa_i/\sum_i\kappa_i$. Let $\mathcal J$ comprise positions in $\mathcal H$ where exactly one token is clipped and its student probability is at least 0.1. With \emph{Neutral text}, these 3,736 and 4,384 positions account for nearly 90\% of total strength. Strength in $\mathcal J$ splits nearly evenly between decreases in the top logit (49.83\% and 49.08\%) and increases (50.17\% and 50.92\%). The interventions in Appendix~\ref{app:paired} classify all triggers at each training step.

\begin{table}[t]
\centering
\small
\setlength{\tabcolsep}{2pt}
\noindent\makebox[\columnwidth][l]{\textbf{(a) Neutral text to Knows answer}}\par
\begin{tabular*}{\columnwidth}{@{\extracolsep{\fill}}llrrr@{}}
\toprule
\shortstack[l]{Neutral\\text} & \shortstack[l]{Knows\\answer} & \shortstack[r]{Seed 42\\count} & \shortstack[r]{Seed 43\\count} & \shortstack[r]{Share of\\$\mathcal H$ (\%)}\\
\midrule
No trigger & No trigger & 8,676 & 9,924 & 58.13\\
No trigger & Down & 721 & 777 & 4.69\\
No trigger & Up & 1,064 & 1,198 & 7.07\\
\addlinespace[2pt]
Down & No trigger & 847 & 986 & 5.73\\
Down & Down & 824 & 942 & 5.52\\
Down & Up & 239 & 243 & 1.51\\
\addlinespace[2pt]
Up & No trigger & 1,120 & 1,289 & 7.53\\
Up & Down & 199 & 250 & 1.40\\
Up & Up & 1,285 & 1,408 & 8.43\\
\midrule
\multicolumn{2}{@{}l}{All positions in $\mathcal H$} & 14,975 & 17,017 & 100.00\\
\bottomrule
\end{tabular*}
\par\medskip
\noindent\makebox[\columnwidth][l]{\textbf{(b) Has read minus Neutral text}}\par
\begin{tabular*}{\columnwidth}{@{\extracolsep{\fill}}lrr@{}}
\toprule
Measure in $\mathcal H$ & Seed & Change [95\% CI]\\
\midrule
Trigger rate (pp) & 42 & $-13.93\;[-15.36,-12.66]$\\
& 43 & $-14.13\;[-15.82,-12.62]$\\
\addlinespace[2pt]
Strength per trigger & 42 & $+0.0417\;[0.0360,0.0484]$\\
& 43 & $+0.0425\;[0.0368,0.0492]$\\
\addlinespace[2pt]
Strength per position & 42 & $-0.0347\;[-0.0382,-0.0309]$\\
& 43 & $-0.0362\;[-0.0416,-0.0308]$\\
\addlinespace[2pt]
Relative change (\%) & 42 & $-38.67\;[-40.81,-36.77]$\\
& 43 & $-39.58\;[-42.62,-35.87]$\\
\bottomrule
\end{tabular*}
\caption{Effects of teacher context at fixed high-entropy positions. (a) Down and Up indicate whether suppression lowers or raises the student's top logit. Shares average the two seeds after aggregating counts. (b) Mean strength per position includes nontriggers. The last two rows give its percentage change relative to \emph{Neutral text}.}
\label{tab:trigger-states}
\end{table}

\paragraph{Uncertainty.}
For each seed we bootstrap the 16 problems 10,000 times, keeping each response intact and recomputing ratios of totals. The estimates below use initial responses with \emph{Neutral text}. Ratios compare $\mathcal H$ with the remaining positions. The strength ratio compares means per trigger, and shares refer to total suppression strength.
\par\smallskip
\noindent\begin{minipage}{\columnwidth}
\captionsetup{type=table}
{\centering\small
\setlength{\tabcolsep}{1.5pt}
\begin{tabular*}{\columnwidth}{@{\extracolsep{\fill}}lrr@{}}
\toprule
Measure & Seed 42 [95\% CI] & Seed 43 [95\% CI]\\
\midrule
Rate in $\mathcal H$ (\%) & 30.14 [27.70, 32.57] & 30.08 [27.57, 32.92]\\
Rate ratio & 53.86 [34.99, 102.03] & 53.01 [35.01, 96.71]\\
Strength ratio & 2.92 [2.32, 6.21] & 2.36 [1.81, 4.50]\\
Share in $\mathcal H$ (\%) & 97.52 [95.44, 99.34] & 96.90 [94.40, 99.05]\\
Share in $\mathcal J$ (\%) & 88.98 [87.41, 90.43] & 89.94 [87.67, 91.89]\\
\bottomrule
\end{tabular*}\par}
\caption{Clipping and suppression by seed (95\% bootstrap CIs).}
\label{tab:entropy-ci}
\end{minipage}\par
\smallskip

\begin{table*}[t]
\centering
\small
\setlength{\tabcolsep}{4pt}
\begin{tabular*}{\textwidth}{@{\extracolsep{\fill}}llrr@{}}
\toprule
Condition & Contrast & Seed 42 [95\% CI] & Seed 43 [95\% CI] \\
\midrule
Neutral text & suppression $-$ mask & $+7.89\ [4.77,11.09]$ & $+8.98\ [5.94,12.11]$ \\
Neutral text & clip $-$ matching & $+8.36\ [5.08,11.64]$ & $+8.05\ [5.16,11.02]$ \\
Neutral text & matching $-$ mask & $+0.08\ [-3.13,3.28]$ & $+0.86\ [-2.27,4.06]$ \\
Neutral text & down only $-$ mask & $+3.91\ [0.63,7.34]$ & $+5.39\ [2.42,8.44]$ \\
Neutral text & up only $-$ mask & $+4.92\ [1.41,8.44]$ & $+6.95\ [3.59,10.31]$ \\
Neutral text & top token $-$ suppression & $-0.47\ [-3.28,2.34]$ & $-0.23\ [-3.05,2.58]$ \\
Has read & suppression $-$ mask & $-5.39\ [-8.67,-2.11]$ & $-2.50\ [-5.94,0.86]$ \\
\midrule
Neutral text, relocation & Moved $-$ matched in place & $-8.83\ [-11.48,-6.09]$ & $-6.17\ [-9.14,-3.28]$ \\
Neutral text, reversal & Reversed $-$ original Top1 & $-10.23\ [-13.13,-7.42]$ & $-9.69\ [-12.66,-6.64]$ \\
Neutral text, random swaps & Random swaps $-$ original Top1 & $-7.89\ [-11.25,-4.61]$ & $-6.64\ [-9.61,-3.67]$ \\
Neutral text, random swaps & Random swaps $-$ reversed & $+2.34\ [-0.86,5.55]$ & $+3.05\ [0.00,6.02]$ \\
Neutral text, random swaps & Random swaps $-$ Base & $-1.17\ [-4.30,1.95]$ & $+0.47\ [-2.58,3.52]$ \\
Swapped & clip $-$ Base & $+4.06\ [1.02,7.03]$ & $+3.67\ [0.55,6.88]$ \\
Swapped & clip $-$ FKL & $+5.70\ [2.81,8.67]$ & $+3.05\ [0.16,5.86]$ \\
Swapped & suppression $-$ mask & $+4.14\ [1.25,7.03]$ & $+2.58\ [-0.39,5.39]$ \\
\midrule
GRPO, question only & suppression $-$ mask & $-5.94\ [-8.91,-2.97]$ & $-3.05\ [-6.17,0.00]$ \\
GRPO, Neutral text & suppression $-$ mask & $+1.02\ [-2.11,4.14]$ & $+4.61\ [1.48,7.73]$ \\
GRPO, change in gain & Neutral text $-$ question only & $+6.95\ [2.58,11.25]$ & $+7.66\ [3.12,12.19]$ \\
Neutral text, step 60 & Switch to matching $-$ keep clipping & $+9.22\ [5.55,12.89]$ & $+3.36\ [0.16,6.64]$ \\
\bottomrule
\end{tabular*}
\caption{Paired differences in Shortest Path Avg@5 (pp) and 95\% bootstrap intervals for each training seed. Each contrast subtracts the right term from the left. The GRPO change in gain compares suppression minus masking across the two contexts. All comparisons use step 20 except the last, which compares two continuations from the same step-40 checkpoint per seed.}
\label{tab:paired}
\end{table*}

\paragraph{Low-probability tokens.}
Equation~\eqref{eq:gradient} bounds the decrease in a clipped logit by $q(B)p(v)\le p(v)$. With neutral text, clipped tokens with $p(v)<10^{-4}$ account for 31.57\% and 20.47\% of $\sum_i\sum_{v\in A_i}d_i(v)$, yet only 0.169 and 0.353 parts per million of $\sum_i\kappa_i$.

\subsection{How Teacher Context Changes Suppression}
\label{app:context-strength}

\paragraph{Trigger frequency and strength.}
At fixed high-entropy positions in the initial responses, replacing \emph{Neutral text} with \emph{Has read} raises mean suppression strength per trigger from 0.301 to 0.343. Yet the trigger rate falls from 30.1\% to 16.1\%. Since mean strength per position is the product of these two quantities, it falls from 0.0905 to 0.0551, a relative decline of 39.1\% averaged across seeds (Table~\ref{tab:trigger-states}b). We pair the same 16 problems across contexts in each of 10,000 bootstrap draws per seed and report percentile intervals.

The same pattern holds across all valid positions in the 16 initial responses per seed. We average $\kappa$ over triggers and compute $G_{\mathrm{sup}}$ over all positions, including nontriggers.
\par\smallskip
\noindent\begin{minipage}{\columnwidth}
\captionsetup{type=table}
{\centering\small
\setlength{\tabcolsep}{2pt}
\begin{tabular*}{\columnwidth}{@{\extracolsep{\fill}}llrrr@{}}
\toprule
Context & Seed & Trigger rate & Mean $\kappa$ & $G_{\mathrm{sup}}$\\
\midrule
Neutral text & 42 & 6.48\% & 0.1419 & 0.018391\\
             & 43 & 6.47\% & 0.1459 & 0.018878\\
Has read & 42 & 3.43\% & 0.1636 & 0.011228\\
         & 43 & 3.39\% & 0.1676 & 0.011359\\
\bottomrule
\end{tabular*}\par}
\caption{Trigger rates and mean suppression strength.}
\label{tab:all-positions}
\end{minipage}\par
\smallskip

With \emph{Has read}, $\mathcal J$ accounts for a larger share of total strength (93.95\% and 94.46\%) than with \emph{Neutral text} (88.98\% and 89.94\%). Its absolute contribution to $G_{\mathrm{sup}}$, however, falls to 64.5\% and 63.2\% of the corresponding values with neutral text.

\paragraph{Training gains from suppression.}
At step 20, the mean gain from restoring suppression to \emph{mask} is $+8.44$~pp with \emph{Neutral text} and $-3.95$~pp with \emph{Has read}. For \emph{Has read}, only the interval for seed~42 excludes zero (Table~\ref{tab:paired}). The paired differences in gains favor \emph{Neutral text} by $13.28\;[8.44,18.13]$ and $11.48\;[6.95,16.09]$~pp.

\paragraph{Changes in location and direction.}
Replacing \emph{Neutral text} with \emph{Knows answer} changes which high-entropy positions trigger clipping (Table~\ref{tab:trigger-states}a). Averaged across seeds, 44.0\% of the original triggers disappear. Among positions that trigger in both contexts, 17.3\% reverse the direction of the top-logit update. These reversals account for 9.7\% of the original triggers. In all, 53.7\% of the original triggers disappear or reverse direction.

Lowering $\tau$ at fixed $p,q$ can only expand $A$ or leave it unchanged. It cannot eliminate a trigger or turn a decrease in the top logit into an increase. Together, these two changes occur at 48.87\% and 49.20\% of the original high-entropy triggers when we change the teacher context.

\section{Training Interventions and Paired Results}
\label{app:paired}

\subsection{Isolating Downward and Upward Updates}

We retain suppression where it lowers the top logit (\emph{down only}, $\downarrow$) or where it raises it (\emph{up only}, $\uparrow$). At each step, both arms mask other triggers and retain FKL elsewhere.

Each direction improves on masking in both seeds (Tables~\ref{tab:paired} and~\ref{tab:sp}). Writing $R$ for Avg@5, we estimate the interaction as
\begin{equation*}
R_{\mathrm{sup}}-R_{\downarrow}-
R_{\uparrow}+R_{\mathrm{mask}}.
\end{equation*}
The estimated interactions are $-0.94\;[-5.23,3.36]$ and $-3.36\;[-7.50,0.86]$~pp for seeds 42 and 43, respectively. Both 95\% intervals span zero.

\begin{table}[t]
\centering
\small
\setlength{\tabcolsep}{3pt}
\renewcommand{\arraystretch}{0.90}
\begin{tabular*}{\columnwidth}{@{\extracolsep{\fill}}lrrr@{}}
\toprule
Training arm & Seed 42 & Seed 43 & Mean \\
\midrule
Neutral text, mask & 70.16 & 69.22 & 69.69 \\
Neutral text, matching & 70.23 & 70.08 & 70.16 \\
Neutral text, down only & 74.06 & 74.61 & 74.34 \\
Neutral text, up only & 75.08 & 76.17 & 75.63 \\
Neutral text, suppression & 78.05 & 78.20 & 78.13 \\
Neutral text, clip & 78.59 & 78.13 & 78.36 \\
Neutral text, top token & 77.58 & 77.97 & 77.77 \\
\midrule
All sources in place & 78.13 & 78.13 & 78.13 \\
Matched in place & 79.69 & 77.58 & 78.63 \\
Matched, moved & 70.86 & 71.41 & 71.13 \\
Matched, reversed & 67.34 & 68.28 & 67.81 \\
Matched, random swaps & 69.69 & 71.33 & 70.51 \\
\midrule
Has read, mask & 71.48 & 70.00 & 70.74 \\
Has read, suppression & 66.09 & 67.50 & 66.80 \\
Swapped, FKL & 69.22 & 71.48 & 70.35 \\
Swapped, clip & 74.92 & 74.53 & 74.73 \\
Swapped, mask & 68.98 & 70.86 & 69.92 \\
Swapped, suppression & 73.13 & 73.44 & 73.28 \\
\bottomrule
\end{tabular*}
\caption{Shortest Path Avg@5 (\%) at step 20. The middle block uses top-token updates with neutral text. Its first three arms remove FKL at matched receivers. Reversal and random swaps retain FKL at all untriggered positions. Relocation uses matched in-place updates as its control, whereas direction interventions use the original Top1 updates.}
\label{tab:sp}
\end{table}

\subsection{Relocating Updates}
\label{app:move}

We match triggers $i\in S$ to distinct untriggered positions $m(i)$ in the same response and answer-tag region, excluding tag boundaries and EOS. Pairs must be at least 16 tokens apart and differ by at most 0.05 in relative progress and 0.25 in top-token log odds. We minimize cost among maximum-cardinality matchings.

Relocation transfers the source's sign $\sigma_i$ and strength $2\kappa_i$ to the receiver's own top token. Both matched arms mask unmatched triggers and remove FKL at receivers. Let $F$ sum FKL over the remaining untriggered positions and $h_u$ denote the Top1 loss at position $u$. For $N$ valid positions,
\begin{equation*}
\begin{aligned}
N\mathcal L_{\mathrm{source}}&=F+\sum_{i\in S}h_i(\sigma_i,\kappa_i),\\
N\mathcal L_{\mathrm{move}}&=F+\sum_{i\in S}h_{m(i)}(\sigma_i,\kappa_i).
\end{aligned}
\end{equation*}
The all-source control removes the same receiver losses and updates every trigger in place.

At step~1, the 4,197 and 4,871 pairs cover 85.88\% and 88.37\% of total source suppression strength. Although matching excludes entropy, both positions fall in $\mathcal H$ in 91.21\% and 91.25\% of pairs. These pairs account for 96.48\% and 96.15\% of suppression strength at matched sources. Mean absolute entropy differences within pairs are 0.2413 and 0.2393 nats.

The trajectories then diverge. Over 20 steps, cumulative Top1 strength after relocation reaches about 71\% of the matched in-place control's. At step~20, responses average 5,109 and 5,156 tokens at evaluation versus 7,792 and 7,716 in the control.

\subsection{Direction Interventions and Question Swapping}
\label{app:swaps}

\begin{table*}[t]
\centering
\footnotesize
\setlength{\tabcolsep}{2pt}
\begin{tabular*}{\textwidth}{@{\extracolsep{\fill}}llrrrrrr@{}}
\toprule
Task and model & Teacher context & FKL & clip & mask & matching & suppression & Top1 \\
\midrule
K\&K, Qwen3-4B & Reference solution & 10.39/13.13 & 79.92/78.59 & --- & --- & --- & --- \\
 & Neutral text & 72.34/71.17 & 80.63/80.70 & 72.11/73.98 & 73.67/73.67 & 82.66/82.11 & 81.17/82.19 \\
 & Already solved & 60.94/64.61 & 81.95/82.11 & 72.97/74.53 & 75.63/74.45 & 83.13/83.36 & 82.97/82.03 \\
 & Doesn't understand & 67.81/70.31 & 76.48/77.81 & --- & --- & --- & --- \\
\midrule
Countdown, Qwen3-4B & Reference solution & 1.25/1.25 & 63.98/63.52 & --- & --- & --- & --- \\
 & Neutral text & 51.56/48.20 & 68.05/67.58 & 63.44/62.27 & 63.13/63.20 & 69.84/67.81 & 70.47/69.77 \\
 & Already solved & 64.77/65.31 & 61.02/62.27 & --- & --- & --- & --- \\
 & Doesn't understand & 64.84/62.66 & 68.59/68.52 & --- & --- & --- & --- \\
\midrule
K\&K, OLMo-3-7B & Multilingual text & 24.84/27.34 & 30.55/28.98 & 25.70/26.72 & 24.38/26.64 & 28.13/30.00 & 29.45/27.34 \\
\midrule
Shortest Path, GRPO & Question only & 75.47/77.19 & 71.64/71.09 & 76.17/73.20 & --- & 70.23/70.16 & --- \\
 & Neutral text & 70.70/72.42 & 75.63/75.39 & 72.34/70.23 & --- & 73.36/74.84 & --- \\
 & Reference solution & 4.14/3.28 & 76.41/75.23 & 67.19/68.52 & --- & 73.75/74.30 & --- \\
\bottomrule
\end{tabular*}
\caption{Avg@5 (\%) on 256 problems per task for training seeds 42/43. Qwen3-4B starts at 76.64\% on K\&K and 65.16\% on Countdown. OLMo-3-7B starts at 26.17\% on the same K\&K problems. The GRPO rows change only the teacher for Qwen3-4B on Shortest Path. Matching and suppression each retain just one component at triggers. Dashes indicate unavailable results.}
\label{tab:external}
\end{table*}

We pair opposite signs within each response and answer-tag region, keeping the progress and log-odds bounds in Appendix~\ref{app:move} but dropping the minimum distance. Both $\kappa$ values must be positive and the larger at most 1.25 times the smaller. Swapping signs preserves each position's top token and strength. Unmatched triggers retain their original updates.

Reversal swaps signs in every pair. Over 20 steps, the affected positions account for 45.73\% and 46.27\% of triggers and 56.47\% and 57.17\% of total suppression strength. The share of strength on downward updates changes by 0.236 and 0.262~pp per step in absolute terms on average.

For random swaps, we also match within strata defined by the 80th percentile of student entropy in each response. We swap each pair independently with probability 0.5. Over 20 steps, swaps affect 23.65\% and 23.73\% of triggers and 29.22\% and 29.25\% of total suppression strength. Both interventions reduce accuracy relative to unmodified Top1. For random swaps versus either reversal or Base, both paired intervals include zero (Table~\ref{tab:paired}).

We permute the 16 questions per batch so each teacher prompt gets a different question. Suppression beats masking in both seeds, but only the seed-42 interval excludes zero.

\subsection{Response Length During Training and Evaluation}
\label{app:train-length}

\begin{figure}[!htbp]
\centering
\includegraphics[width=\columnwidth]{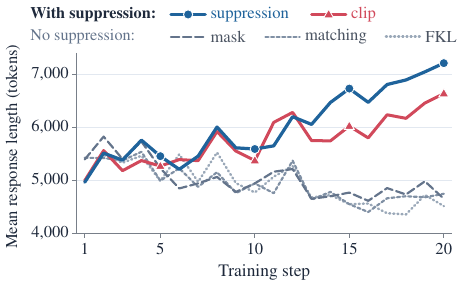}
\caption{Mean training response length on Shortest Path with neutral text (8,192-token limit). Each point averages 32 responses generated before the update, 16 per seed.}
\label{fig:train-length}
\end{figure}

Training uses no length reward. From step 7 through 20, suppression lengthens responses at every step in both seeds, whether or not we retain matching (Figure~\ref{fig:train-length}). Without matching, the mean gap grows from $-101$ tokens in steps 1--5 to $+2{,}114$ in steps 16--20. With matching, it grows from $-74$ to $+1{,}618$. Total token counts rise by 19.8\% and 16.3\%, respectively.

Even among untruncated responses, the two gaps in steps 16--20 are at least 1,756 and 1,359 tokens. Of 160 responses per arm, the 8,192-token limit truncates 32 with suppression alone, 17 with clipping and one in each control. For $T$ tokens and $c$ truncations, the mean over untruncated responses lies between $(T-8{,}192c)/(160-c)$ and $T/(160-c)$.

At evaluation (step~20), suppression adds about 2,913 tokens per response without matching and 2,151 with it. Matching alone adds about 35 over masking (Table~\ref{tab:factor}).

\section{Additional Tasks and Training Trajectories}
\label{app:scope}

\subsection{Procedural Tasks and OLMo-3-7B}
\label{app:procedural}

\paragraph{Training sets.}
We train separately on K\&K and Countdown. Each 20-step run uses 320 distinct problems from a pool of 2,048. Training excludes the K\&K setting with seven characters and width four (64 test problems) and Countdown inputs with seven or eight numbers (128 test problems) (Appendix~\ref{app:eval}).

\paragraph{OLMo-3-7B.}
In the two-seed K\&K study, we append the same unrelated 6,088-token passage to each teacher prompt. It cycles 14 times through five descriptions of a room at dusk (French, Chinese, Spanish, Russian, Arabic), then repeats the first three. We chose it because $K_0>0.01$ for both seeds on all three procedural tasks. It differs from reference solutions in length, language mix, and repetition. We train LoRA adapters with AdamW using 16 problems per step. With clip, 98.44\% and 99.69\% of training responses reach the 8,192-token limit.

\paragraph{Initial disagreement.}
We report $10^3 K_0$ by student seed below. Table~\ref{tab:disagreement-gains} uses the means for Countdown and Shortest Path. We freeze the GRPO teacher after 80 steps (seed 42).

\smallskip
\noindent\begin{minipage}{\columnwidth}
\captionsetup{type=table}
{\small\setlength{\tabcolsep}{2pt}
\noindent\begin{tabular*}{\columnwidth}{@{\extracolsep{\fill}}lrrr@{}}
\toprule
Context & Seed 42 & Seed 43 & Mean\\
\midrule
\multicolumn{4}{@{}l}{\emph{Countdown, initial Qwen3-4B teacher}}\\
Doesn't understand & 3.8066 & 4.1075 & 3.957\\
Already solved & 5.3683 & 10.3812 & 7.875\\
Neutral text & 11.3062 & 10.9740 & 11.140\\
\midrule
\multicolumn{4}{@{}l}{\emph{Shortest Path, GRPO teacher}}\\
Question only & 0.9073 & 0.8366 & 0.872\\
Neutral text & 10.0791 & 7.0466 & 8.563\\
\midrule
\multicolumn{4}{@{}l}{\emph{K\&K, OLMo-3-7B}}\\
Multilingual text & 12.0139 & 10.5581 & 11.286\\
\bottomrule
\end{tabular*}\par}
\caption{Initial disagreement ($10^3 K_0$) by student seed.}
\label{tab:initial-kl-seeds}
\end{minipage}\par

\paragraph{Paired comparisons.}
Tables~\ref{tab:qwen-pairs} and~\ref{tab:olmo-pairs} show selected paired differences (Appendix~\ref{app:stats}). Both seeds share one Base evaluation per model and task.

\paragraph{Reference solutions and neutral text.}
Replacing neutral text with a reference solution increases mean $10^3 K_0$ most on Countdown. For the initial Qwen3-4B teacher, we match prompt lengths to within four tokens per problem and score both contexts on the same 16 initial student responses per task and seed (Eq.~\eqref{eq:k0}). We report the ratio of these means and treat accuracy differences between contexts as point estimates.

\smallskip
\noindent\begin{minipage}{\columnwidth}
\captionsetup{type=table}
{\small\setlength{\tabcolsep}{2pt}
\noindent\begin{tabular*}{\columnwidth}{@{\extracolsep{\fill}}lrrr@{}}
\toprule
Task & Neutral text & Reference & Ref./neutral\\
\midrule
Shortest Path & 8.236 & 54.658 & 6.64\\
K\&K & 4.403 & 42.318 & 9.61\\
Countdown & 11.140 & 171.869 & 15.43\\
\bottomrule
\end{tabular*}\par}
\caption{Mean $10^3 K_0$ by context and the reference-to-neutral ratio.}
\label{tab:initial-kl-contexts}
\end{minipage}\par

\begin{table*}[p]
\centering
\small
\setlength{\tabcolsep}{1.8pt}
\renewcommand{\arraystretch}{1.31}
\newcommand{\pairCell}[3]{\makebox[30pt][r]{$#2$}\hspace{4pt}\makebox[#1][l]{$[#3]$}}
\newcommand{\pairMean}[3][57pt]{\pairCell{#1}{\mathbf{#2}}{#3}}
\newcommand{\pairSeed}[2]{\pairCell{57pt}{#1}{#2}}
\newcommand{\seedPair}[2]{\makebox[30pt][r]{$#1$}\,/\,\makebox[30pt][l]{$#2$}}
\begin{tabular*}{\textwidth}{@{\extracolsep{\fill}}lcccc@{}}\toprule
&\multicolumn{2}{c}{\textbf{clip $-$ FKL}} & \multicolumn{2}{c}{\textbf{clip $-$ Base}}\\\cmidrule(lr){2-3}\cmidrule(lr){4-5}
Teacher context & Mean [95\% CI] & Seeds 42 / 43 & Mean [95\% CI] & Seeds 42 / 43\\\midrule
\rowcolor[gray]{.942}\multicolumn{5}{@{}l}{\hspace{3pt}\textbf{(a) K\&K}}\\
Neutral text & \pairMean[61pt]{+8.91}{6.80,11.09} & \seedPair{+8.28}{+9.53} & \pairMean[61pt]{+4.02}{1.48,6.60} & \seedPair{+3.98}{+4.06}\\
Already solved & \pairMean[61pt]{+19.26}{16.48,22.03} & \seedPair{+21.02}{+17.50} & \pairMean[61pt]{+5.39}{2.85,7.97} & \seedPair{+5.31}{+5.47}\\
Doesn't understand & \pairMean[61pt]{+8.09}{5.47,10.74} & \seedPair{+8.67}{+7.50} & \pairMean[61pt]{+0.51}{-2.11,3.16} & \seedPair{-0.16}{+1.17}\\
Reference solution & \pairMean[61pt]{+67.50}{64.02,70.90} & \seedPair{+69.53}{+65.47} & \pairMean[61pt]{+2.62}{0.08,5.16} & \seedPair{+3.28}{+1.95}\\
\midrule
\rowcolor[gray]{.942}\multicolumn{5}{@{}l}{\hspace{3pt}\textbf{(b) Countdown}}\\
Neutral text & \pairMean[61pt]{+17.93}{14.69,21.33} & \seedPair{+16.48}{+19.38} & \pairMean[61pt]{+2.66}{-0.08,5.39} & \seedPair{+2.89}{+2.42}\\
Already solved & \pairMean[61pt]{-3.40}{-5.78,-1.02} & \seedPair{-3.75}{-3.05} & \pairMean[61pt]{-3.52}{-6.48,-0.63} & \seedPair{-4.14}{-2.89}\\
Doesn't understand & \pairMean[61pt]{+4.80}{2.42,7.19} & \seedPair{+3.75}{+5.86} & \pairMean[61pt]{+3.40}{0.63,6.17} & \seedPair{+3.44}{+3.36}\\
Reference solution & \pairMean[61pt]{+62.50}{58.79,66.25} & \seedPair{+62.73}{+62.27} & \pairMean[61pt]{-1.41}{-4.02,1.25} & \seedPair{-1.17}{-1.64}\\
\bottomrule
\end{tabular*}

\par\vspace{8pt}
\begin{tabular*}{\textwidth}{@{\extracolsep{\fill}}lccc@{}}\toprule
\rowcolor[gray]{.942}\multicolumn{4}{@{}l}{\hspace{3pt}\textbf{(c) K\&K with \emph{Already solved}}}\\
Difference & Fixed-seed mean & Seed 42 & Seed 43\\\midrule
suppression $-$ mask & \pairMean{+9.49}{7.42,11.56} & \pairSeed{+10.16}{7.19,13.13} & \pairSeed{+8.83}{6.09,11.64}\\
clip $-$ matching & \pairMean{+6.99}{4.65,9.38} & \pairSeed{+6.33}{3.20,9.61} & \pairSeed{+7.66}{4.53,10.78}\\
\textbf{suppression $-$ matching} & \pairMean{+8.20}{6.02,10.43} & \pairSeed{+7.50}{4.69,10.39} & \pairSeed{+8.91}{5.86,11.95}\\
\addlinespace[3.5pt]
Top1 $-$ clip & \pairMean{+0.47}{-1.52,2.34} & \pairSeed{+1.02}{-1.64,3.75} & \pairSeed{-0.08}{-2.73,2.58}\\
Top1 $-$ Base & \pairMean{+5.86}{3.20,8.52} & \pairSeed{+6.33}{3.52,9.06} & \pairSeed{+5.39}{2.34,8.44}\\
Top1 $-$ FKL & \pairMean{+19.73}{16.99,22.50} & \pairSeed{+22.03}{18.67,25.39} & \pairSeed{+17.42}{14.06,20.78}\\
\bottomrule
\end{tabular*}
\caption{\textbf{Qwen3-4B.} Paired differences in step-20 Avg@5 on 256 problems per task, in percentage points. Panels (a) and (b) show the fixed-seed mean with its 95\% interval and the two seed estimates. Panel (c) also gives 95\% intervals for each seed. We average the paired differences across seeds within each problem before resampling problems.}
\label{tab:qwen-pairs}

\par\vspace{20pt}
\captionsetup{type=table}
\begin{tabular*}{\textwidth}{@{\extracolsep{\fill}}lccc@{}}\toprule
\rowcolor[gray]{.942}\multicolumn{4}{@{}l}{\hspace{3pt}\textbf{(a) K\&K with multilingual text}}\\
Difference & Fixed-seed mean & Seed 42 & Seed 43\\\midrule
clip $-$ FKL & \pairMean{+3.67}{1.33,6.02} & \pairSeed{+5.70}{2.42,8.91} & \pairSeed{+1.64}{-1.72,4.92}\\
clip $-$ Base & \pairMean{+3.59}{0.86,6.29} & \pairSeed{+4.38}{1.17,7.58} & \pairSeed{+2.81}{-0.31,5.94}\\
\addlinespace[3.5pt]
suppression $-$ mask & \pairMean{+2.85}{0.47,5.27} & \pairSeed{+2.42}{-0.86,5.78} & \pairSeed{+3.28}{0.16,6.41}\\
clip $-$ matching & \pairMean{+4.26}{2.07,6.37} & \pairSeed{+6.17}{2.89,9.38} & \pairSeed{+2.34}{-0.86,5.47}\\
\textbf{suppression $-$ matching} & \pairMean{+3.55}{1.52,5.59} & \pairSeed{+3.75}{0.47,6.95} & \pairSeed{+3.36}{0.39,6.25}\\
\bottomrule
\end{tabular*}

\par\vspace{8pt}
\begin{tabular*}{\textwidth}{@{\extracolsep{\fill}}lcc@{}}\toprule
\rowcolor[gray]{.942}\multicolumn{3}{@{}l}{\hspace{3pt}\textbf{(b) Additional K\&K contexts (seed 42 only)}}\\
Teacher context & clip $-$ FKL & clip $-$ Base\\\midrule
Neutral text & \pairSeed{+1.95}{-1.25,5.23} & \pairSeed{+1.25}{-2.11,4.69}\\
Swapped questions & \pairSeed{+0.86}{-2.58,4.30} & \pairSeed{+3.13}{0.00,6.25}\\
Reference solution & \pairSeed{+1.80}{-1.33,4.92} & \pairSeed{+4.38}{1.09,7.66}\\
\bottomrule
\end{tabular*}
\caption{\textbf{OLMo-3-7B.} Paired differences in step-20 Avg@5 on the same 256 K\&K problems, in percentage points with 95\% confidence intervals. Only the multilingual context has both training seeds.}
\label{tab:olmo-pairs}
\end{table*}

\paragraph{Component comparisons.}
On K\&K, restoring suppression improves mean accuracy with and without preference matching on both models (Tables~\ref{tab:qwen-pairs}c and~\ref{tab:olmo-pairs}a). Without matching, the gains are 9.49~pp for Qwen3-4B with \emph{Already solved} and 2.85~pp for OLMo-3-7B with multilingual text. With matching, they are 6.99 and 4.26~pp. All four fixed-seed mean intervals lie above zero, though one seed's interval spans zero in each OLMo-3-7B comparison.

Qwen3-4B reaches 82.50\% with Top1 (Eq.~\eqref{eq:top}). Both intervals for its difference from clip span zero. For OLMo-3-7B with multilingual text, the intervals for clip's mean gains over FKL and Base both lie above zero. The other three contexts have only one training seed, and all three intervals for clip versus FKL include zero (Table~\ref{tab:olmo-pairs}b).

\paragraph{Gains across contexts.}
In seven of eight Qwen3-4B settings, clip outperforms FKL in both seeds (Table~\ref{tab:qwen-pairs}a,b). The exception is Countdown with \emph{Already solved}. Under this instruction, clip trails FKL by 3.40~pp on Countdown but leads by 19.26~pp on K\&K on average.

With reference solutions, the large gains over FKL mainly reflect low FKL accuracy. On Countdown, clip raises accuracy from 1.25\% to 63.75\%, still 1.41~pp below Base on average, with the interval spanning zero. On K\&K, clip raises accuracy from 11.76\% to 79.26\%, 2.62~pp above Base.

\begin{table*}[!t]
\centering
\small
\setlength{\tabcolsep}{2.2pt}
\renewcommand{\arraystretch}{1.10}
\begin{tabular*}{\textwidth}{@{\extracolsep{\fill}}lllrrrrrrrr@{}}
\toprule
& & & \multicolumn{2}{c}{AIME 2024} & \multicolumn{2}{c}{AIME 2025} & \multicolumn{2}{c}{HMMT 2025} & \multicolumn{2}{c}{Three-exam average} \\
\cmidrule(lr){4-5}\cmidrule(lr){6-7}\cmidrule(lr){8-9}\cmidrule(l){10-11}
Step & Context & Objective & Seeds 42/43 & Mean & Seeds 42/43 & Mean & Seeds 42/43 & Mean & Seeds 42/43 & Mean \\
\midrule
\multicolumn{3}{@{}l}{Base (untrained)} &  & 61.88 &  & 49.38 &  & 30.00 &  & 47.08 \\
\midrule
\multirow{5}{*}{20} & \multirow{5}{*}{\shortstack[l]{Reference\\solution}} & FKL & 63.33/61.88 & \underline{62.60} & 48.96/48.96 & \textbf{48.96} & 30.00/30.63 & 30.31 & 47.43/47.15 & 47.29 \\
 &  & mask & 60.63/62.29 & 61.46 & 47.71/46.67 & 47.19 & 31.25/29.58 & 30.42 & 46.53/46.18 & 46.35 \\
 &  & suppression & 61.88/64.17 & \textbf{63.02} & 48.75/48.54 & 48.65 & 30.21/31.46 & \underline{30.83} & 46.94/48.06 & 47.50 \\
 &  & Top1 & 63.75/62.29 & \textbf{63.02} & 48.96/48.54 & \underline{48.75} & 31.67/30.00 & \underline{30.83} & 48.13/46.94 & \underline{47.53} \\
 &  & clip & 63.96/62.08 & \textbf{63.02} & 47.92/48.96 & 48.44 & 32.71/31.46 & \textbf{32.08} & 48.19/47.50 & \textbf{47.85} \\
\midrule
\multirow{12}{*}{40} & \multirow{6}{*}{\shortstack[l]{Reference\\solution}} & FKL & 61.46/61.25 & 61.35 & 49.38/45.21 & 47.29 & 29.38/30.83 & 30.10 & 46.74/45.76 & 46.25 \\
 &  & mask & 59.17/61.46 & 60.31 & 45.00/49.38 & 47.19 & 29.38/30.42 & 29.90 & 44.51/47.08 & 45.80 \\
 &  & matching & 60.00/62.29 & 61.15 & 48.54/46.88 & 47.71 & 30.00/30.83 & 30.42 & 46.18/46.67 & 46.42 \\
 &  & suppression & 64.38/63.96 & \underline{64.17} & 55.42/56.04 & \textbf{55.73} & 35.63/35.42 & \textbf{35.52} & 51.81/51.81 & \textbf{51.81} \\
 &  & Top1 & 66.88/61.88 & \textbf{64.38} & 54.58/53.96 & \underline{54.27} & 34.38/32.08 & \underline{33.23} & 51.94/49.31 & \underline{50.63} \\
 &  & clip & 63.54/64.79 & \underline{64.17} & 53.13/48.96 & 51.04 & 32.71/32.29 & 32.50 & 49.79/48.68 & 49.24 \\
\cmidrule(l){2-11}
 & \multirow{6}{*}{\shortstack[l]{Neutral\\text}} & FKL & 63.13/62.92 & 63.02 & 44.79/45.21 & 45.00 & 30.21/30.21 & 30.21 & 46.04/46.11 & 46.08 \\
 &  & mask & 62.29/60.42 & 61.35 & 45.63/43.96 & 44.79 & 30.21/30.83 & 30.52 & 46.04/45.07 & 45.56 \\
 &  & matching & 59.58/61.67 & 60.63 & 45.63/46.88 & 46.25 & 29.17/30.63 & 29.90 & 44.79/46.39 & 45.59 \\
 &  & suppression & 63.54/61.25 & 62.40 & 50.63/46.88 & 48.75 & 31.67/32.50 & 32.08 & 48.61/46.88 & 47.74 \\
 &  & Top1 & 64.17/64.38 & \underline{64.27} & 49.17/49.79 & \underline{49.48} & 33.13/33.13 & \underline{33.13} & 48.82/49.10 & \underline{48.96} \\
 &  & clip & 64.58/64.17 & \textbf{64.38} & 52.08/50.83 & \textbf{51.46} & 35.63/32.71 & \textbf{34.17} & 50.76/49.24 & \textbf{50.00} \\
\midrule
\multirow{10}{*}{60} & \multirow{5}{*}{\shortstack[l]{Reference\\solution}} & FKL & 61.88/61.25 & 61.56 & 47.50/49.17 & 48.33 & 28.33/31.04 & 29.69 & 45.90/47.15 & 46.53 \\
 &  & mask & 61.67/58.13 & 59.90 & 44.58/49.38 & 46.98 & 26.88/30.42 & 28.65 & 44.38/45.97 & 45.17 \\
 &  & suppression & 61.25/64.79 & \underline{63.02} & 55.63/52.92 & \textbf{54.27} & 36.25/33.96 & \underline{35.10} & 51.04/50.56 & \underline{50.80} \\
 &  & Top1 & 65.63/64.79 & \textbf{65.21} & 53.96/53.75 & \underline{53.85} & 36.25/36.25 & \textbf{36.25} & 51.94/51.60 & \textbf{51.77} \\
 &  & clip & 60.63/60.21 & 60.42 & 50.00/50.42 & 50.21 & 31.88/33.33 & 32.60 & 47.50/47.99 & 47.74 \\
\cmidrule(l){2-11}
 & \multirow{5}{*}{\shortstack[l]{Neutral\\text}} & FKL & 60.00/61.67 & 60.83 & 48.54/47.50 & 48.02 & 31.04/28.54 & 29.79 & 46.53/45.90 & 46.22 \\
 &  & mask & 61.25/62.29 & 61.77 & 46.46/44.17 & 45.31 & 31.25/29.79 & 30.52 & 46.32/45.42 & 45.87 \\
 &  & suppression & 63.96/64.17 & \textbf{64.06} & 51.88/48.96 & 50.42 & 34.79/33.13 & \underline{33.96} & 50.21/48.75 & \underline{49.48} \\
 &  & Top1 & 62.71/59.38 & 61.04 & 52.29/51.04 & \underline{51.67} & 32.92/33.96 & 33.44 & 49.31/48.13 & 48.72 \\
 &  & clip & 62.29/65.63 & \underline{63.96} & 52.08/54.38 & \textbf{53.23} & 33.75/35.42 & \textbf{34.58} & 49.38/51.81 & \textbf{50.59} \\
\bottomrule
\end{tabular*}
\caption{\textbf{Math Avg@16 (\%) by exam and training step.} Pairs show training seeds 42/43. The final two columns average the three exams equally. Within each step and teacher context, bold and underlining mark the highest and second-highest means across objectives, including ties. We evaluate Base once. Only the reference-solution runs have step-20 scores.}
\label{tab:math}
\end{table*}

\subsection{Mathematics Training and Results}
\label{app:math}

We train Qwen3-4B on a pool of 10,000 NuminaMath examples \citep{li2024numinamath} ordered by training seed. The student sees the problem and response template. The frozen teacher also sees the full solution and final answer or one of the two neutral passages in Appendix~\ref{app:input} at its original length. We resume reference-solution runs from step 20 and train neutral-text runs continuously to step 60. The generation limit and optimizer settings match the main experiment.

Base scores 47.08\% across the three exams (1,440 responses, Appendix~\ref{app:eval}). We compare contexts at steps 40 and 60.

\begin{samepage}
\textbf{Training progress.} Suppression alone exceeds masking on the three-exam average in both seeds at every reported checkpoint for each context (Table~\ref{tab:math}). With reference solutions, the mean gain grows from 1.15~pp at step 20 to 6.01~pp at step 40.\par
\end{samepage}

Over the same period, clip improves on all three exams, most on AIME 2025 ($+2.60$~pp). Its truncation rate rises from 15.21\% to 17.88\%, compared with 16.28\% for FKL at step 40.

\textbf{Individual exams.} At step 40, clip has the highest two-seed mean on all three exams with neutral text. On AIME 2024, it leads Top1 by one correct response out of 960. With reference solutions, Top1 leads on AIME 2024 and suppression alone leads on AIME 2025 and HMMT. At this step, clip falls below Base only on AIME 2025 with reference solutions in seed 43 ($-0.42$~pp).

\textbf{Step 60.} Clip's mean gain over FKL is larger with neutral text (4.38~pp) than with reference solutions (1.22~pp). On AIME 2024 with reference solutions, clip trails FKL in both seeds by 1.15~pp on average.

\section{Reference Solutions and Continued Training on Shortest Path}
\label{app:late}

\subsection{Giving the Teacher the Correct Route}
\label{app:reference}

\paragraph{Initial teacher.}
With the correct route and a proof of optimality, FKL training collapsed in both seeds. At step~14, short, incorrect routes made up over half the batch in each run. Under clipping, replacing neutral text with the reference solution changed mean Avg@5 by $-0.86$~pp at step~20 and $+0.08$~pp at step~40.

Step~40 is the first checkpoint with scores for both FKL and clip in both contexts. The two FKL checkpoints with neutral text come from independent runs. We report Avg@5 (\%) on the same 256 problems.

\begin{table*}[!t]
\begin{minipage}[t]{0.48125\textwidth}\vspace{0pt}
\captionsetup{type=table}
\small
\setlength{\tabcolsep}{1pt}
\begin{tabular*}{\linewidth}{@{\extracolsep{\fill}}lllrrr@{}}
\toprule
Step & Context & Objective & Seed 42 & Seed 43 & Mean \\
\midrule
20 & Reference & mask & 68.83 & 69.77 & 69.30 \\
   &           & suppression & 75.63 & 72.97 & 74.30 \\
   &           & Top1 & 76.41 & 75.94 & 76.17 \\
   &           & clip & 76.41 & 78.59 & 77.50 \\
   & Neutral   & FKL & 67.34 & 69.53 & 68.44 \\
   &           & clip & 78.59 & 78.13 & 78.36 \\
\midrule
40 & Reference & FKL & 1.41 & 1.02 & 1.21 \\
   &           & clip & 78.44 & 78.44 & 78.44 \\
   & Neutral   & FKL & 70.08 & 70.16 & 70.12 \\
   &           & clip & 77.81 & 78.91 & 78.36 \\
\bottomrule
\end{tabular*}
\caption{Shortest Path Avg@5 (\%) with the initial teacher.}
\label{tab:initial-teacher}
\end{minipage}%
\hfill%
\begin{minipage}[t]{0.48125\textwidth}\vspace{0pt}
\captionsetup{type=table}
\small
\setlength{\tabcolsep}{1pt}
\begin{tabular*}{\linewidth}{@{\extracolsep{\fill}}lrr@{}}
\toprule
Step 20 (pp) & Seed 42 [95\% CI] & Seed 43 [95\% CI] \\
\midrule
\multicolumn{3}{@{}l}{\emph{Initial teacher, reference solution}}\\
Supp. $-$ mask & $+6.80\,[3.75,9.92]$ & $+3.20\,[-0.08,6.56]$ \\
clip $-$ supp. & $+0.78\,[-1.95,3.52]$ & $+5.63\,[2.66,8.75]$ \\
\midrule
\multicolumn{3}{@{}l}{\emph{GRPO teacher, reference solution}}\\
Supp. $-$ mask & $+6.56\,[3.20,10.00]$ & $+5.78\,[2.34,9.22]$ \\
\multicolumn{3}{@{}l}{\emph{GRPO teacher, clip}}\\
Ref. $-$ neutral & $+0.78\,[-2.11,3.67]$ & $-0.16\,[-3.20,2.89]$ \\
\bottomrule
\end{tabular*}
\caption{Paired differences in Shortest Path Avg@5 at step 20 (pp).}
\label{tab:reference-pairs}
\end{minipage}
\par\bigskip
\captionsetup{type=table}
\centering
\small
\setlength{\tabcolsep}{3pt}
\begin{tabular*}{\textwidth}{@{\extracolsep{\fill}}rllrrr@{}}
\toprule
\multicolumn{6}{@{}l}{\textbf{(a) Shortest Path Avg@5 (\%)}}\\
Step & Objective & Intervention at step 40 & Seed 42 & Seed 43 & Mean \\
\midrule
20 & clip & --- & 78.59 & 78.13 & 78.36 \\
40 & clip & --- & 77.81 & 78.91 & 78.36 \\
60 & clip & None & 67.89 & 70.31 & 69.10 \\
80 & clip & None & 62.81 & 66.09 & 64.45 \\
\midrule
60 & matching & Switch objective, retain optimizer state & 77.11 & 73.67 & 75.39 \\
60 & clip & Reset first moment & 72.89 & 74.77 & 73.83 \\
60 & matching & Switch objective, reset first moment & 73.75 & 75.16 & 74.45 \\
60 & clip & Half-cosine learning rate decay & 74.38 & 73.05 & 73.71 \\
\bottomrule
\end{tabular*}
\par\smallskip
\begin{tabular*}{\textwidth}{@{\extracolsep{\fill}}lrr@{}}
\toprule
\textbf{(b) Paired differences (pp)} & Seed 42 [95\% CI] & Seed 43 [95\% CI] \\
\midrule
Switch $-$ clip, optimizer state retained & $+9.22\,[5.55,12.89]$ & $+3.36\,[0.16,6.64]$ \\
Switch $-$ clip, first moment reset in both arms & $+0.86$ & $+0.39$ \\
Change in switching gain (reset $-$ retained) & $-8.36\,[-12.42,-4.38]$ & $-2.97\,[-7.34,1.41]$ \\
Change in suppression gain (late $-$ early), $\Delta_{\mathrm{phase}}$ & $-17.58\,[-22.66,-12.58]$ & $-11.41\,[-15.78,-6.95]$ \\
\midrule
clip with first moment reset $-$ original clip & $+5.00\,[1.95,8.13]$ & $+4.45\,[1.56,7.42]$ \\
clip with learning rate decay $-$ original clip & $+6.48\,[3.52,9.53]$ & $+2.73\,[-0.08,5.55]$ \\
\bottomrule
\end{tabular*}
\caption{\textbf{Continued training with the initial teacher and neutral text.} The first four rows track the original clip runs. For each seed, all interventions start from the same step-40 checkpoint. Switching retains only preference matching at triggered positions. Panel (b) compares step-60 scores except for $\Delta_{\mathrm{phase}}$, which also uses step~20. The comparison with both first moments reset gives point estimates only.}
\label{tab:late}
\end{table*}
\newpage
With reference solutions at step~20, both seeds gained from suppression over masking, though only seed~42's interval excluded zero. The additional gain from preference matching came mainly from seed~43.

\paragraph{GRPO teacher.}
With the same reference inputs, suppression improved on masking in both seeds (Table~\ref{tab:external}). Under clipping, the effect of replacing neutral text with the reference solution had opposite signs across seeds, with both paired intervals spanning zero.

\newpage
\subsection{Paired Comparisons Across Training Stages}
\label{app:trajectory}

With the optimizer state intact, switching to preference matching alone at step~40 reduced the subsequent decline in accuracy in both seeds (Table~\ref{tab:late}). At step~60 the switch gained 6.29~pp on average over continued clipping, but accuracy still fell 2.97~pp from step~40.

Let $R_t$ denote Avg@5 at step $t$. We compare the gain from suppression across two 20-step windows,
\[
\begin{aligned}
\Delta_{\mathrm{phase}}={}&
(R_{60}^{\mathrm{clip}}-R_{60}^{\mathrm{switch}})\\
&-(R_{20}^{\mathrm{clip}}-R_{20}^{\mathrm{pref}}).
\end{aligned}
\]
\newpage
In the early window, we compare clip with matching alone from initialization (Table~\ref{tab:paired}). In the late window, both branches start from the same step-40 clip checkpoint and retain the optimizer state. One continues clipping and the other switches to matching alone. Each branch samples on policy. The gain from suppression reversed sign in both seeds, and both paired intervals for $\Delta_{\mathrm{phase}}$ lie below zero.

Resetting only the optimizer's first moment in both branches reduced the estimated switching gain to less than one point in each seed. Only seed~42's interval for this reduction excludes zero. With clipping retained, resetting the first moment improved accuracy in both seeds. Half-cosine learning rate decay also gave positive point estimates, but the interval for seed~43 spans zero.

\end{document}